\documentclass[10pt,twocolumn,letterpaper]{article}

\usepackage[pagenumbers]{cvpr}%

\usepackage{graphicx}
\graphicspath{{figures/}}
\usepackage{tikz}
\usetikzlibrary{shapes.geometric, calc, arrows.meta, positioning, fit, backgrounds}
\usepackage{pgfplots}
\pgfplotsset{compat=1.16}
\pgfdeclareplotmark{solidstar}{%
  \node[star, star points=5, star point ratio=2.618, fill=red!80!black, draw=none,
        line join=miter, sharp corners, inner sep=0pt, minimum size=7.2pt, anchor=center]{};%
}
\usepackage{fontawesome5}
\newcommand{\fireicon}{\textcolor{orange!85!red}{\faFire}}
\newcommand{\iceicon}{\textcolor{cyan!60!blue}{\faSnowflake}}
\usepackage{cuted}

\usepackage{xcolor}
\usepackage{colortbl}
\usepackage{multirow}

\usepackage{times}
\usepackage{amsmath}
\usepackage{algorithm}
\usepackage{listings}

\let\cvprorigabstract\abstract
\renewcommand\abstract{\setlength{\parskip}{0pt}\cvprorigabstract}

\definecolor{cvprblue}{rgb}{0.21,0.49,0.74}
\usepackage[pagebackref,breaklinks,colorlinks,allcolors=cvprblue]{hyperref}
\hypersetup{pdftitle={CycleDrift: One-Step Unpaired Image Translation with Drifting Models},
  pdfauthor={Diego Hern\'andez Ant\'on, Serkan Sulun, Yuanzhi Zhu, Muhammad Atif Butt, Joost van de Weijer}}

\def\confName{CVPR}
\def\confYear{2027}

\title{CycleDrift: One-Step Unpaired Image Translation with Drifting Models}

\author{Diego Hernández Antón$^{1,2}$ \quad Serkan Sulun$^{1}$ \quad Yuanzhi Zhu$^{3}$ \\ 
Muhammad Atif Butt$^{1,2}$ \quad Joost van de Weijer$^{1,2}$ \vspace{0.2cm} \\
$^{1}$ Computer Vision Center \quad $^{2}$ Universitat Autònoma de Barcelona
\quad $^{3}$ École Polytechnique}

\begin{document}

\maketitle

\begin{abstract}
Cycle consistency unlocked unpaired image translation; however, diffusion models cannot leverage it directly due to the prohibitive cost of backpropagating through iterative denoising steps. In contrast, recent drifting models generate images in a single function evaluation without adversarial losses, making end-to-end cycle constraints computationally practical. We therefore introduce CycleDrift, combining diffusion-grade visual quality with efficient one-step generation for unpaired translation. We realize CycleDrift by coupling two single-step generators under cycle consistency and a non-adversarial distribution-matching objective. As this results in deterministic mappings, we further propose CycleDrift-Z to enable multimodality by conditioning on discrete latent codes, interpolable for intermediate styles. Lightweight encoders recover these latents during training, eliminating the discriminators and regularization terms continuous approaches use for latent codes. Across six translation tasks on AFHQ and CelebA-HQ, CycleDrift matches the realism of the state-of-the-art diffusion translator in both metrics and user preference while running $296\times$ faster. Furthermore, CycleDrift-Z achieves diverse, code-consistent translations without sacrificing quality or speed. The code is available at \url{https://github.com/Diiego-HA/CycleDrift}.
\end{abstract}    
\section{Introduction}
\label{sec:intro}

Image-to-image translation maps images between domains while preserving their content, with applications in graphic design~\cite{pang2021image}, medical imaging~\cite{mcnaughton2023machine}, and remote sensing~\cite{li2020sar}.
Early models were trained on paired data, where each source image has a single aligned target~\cite{isola2017image}.
This assumption rarely holds for real-world data, which is often multimodal, since one source image can match many targets.

CycleGAN~\cite{zhu2017unpaired} showed that image-to-image translation models can be trained on unpaired data. It builds on Generative Adversarial Networks (GANs)~\cite{goodfellow2014generative} and resolves the ambiguity of the unpaired setting through cycle consistency, a constraint requiring translated images to be recoverable when mapped back to their domain of origin. 
Diffusion models~\cite{ho2020denoising, song2020score} have replaced GANs as the leading generative paradigm due to their superior training stability and output sample quality, but they generate images through a multi-step denoising process, which makes sampling slow and costly.
Since backpropagating the cycle-consistency objective through this iterative trajectory is memory-prohibitive, diffusion-based unpaired methods typically adopt indirect strategies~\cite{meng2022sdedit, choi2021ilvr, zhao2022egsde, kim2024unsb} instead of end-to-end cycle consistency.
Recent methods are only partial exceptions, and all remain adversarial: CycleDiff~\cite{cyclediff} applies step-wise cycle consistency in an iterative diffusion process, whereas CycleGAN-Turbo~\cite{cycleganturbo} and CycleVAR~\cite{liu2025cyclevar} translate images in a single step but require pretrained diffusion and autoregressive models, respectively.

Drifting models~\cite{deng2026drifting} have emerged as a new generative paradigm that combines appealing properties of both diffusion models and GANs.
Like diffusion models, they are non-adversarial: the generator is trained to match a target computed from a kernel-based drifting field rather than against a discriminator. 
As with GANs, they generate in a single function evaluation by absorbing the iterative evolution of the pushforward distribution into the training loop. These properties make drifting ideal for unpaired translation, as single-step generation makes exact, end-to-end cycle consistency tractable without discriminators or pretrained generators.
We therefore adapt the drifting paradigm to unpaired image translation under cycle consistency, presenting both a deterministic and a multimodal variant.

We first introduce CycleDrift by adapting drifting models to translation: two single-step generators take images of one domain as input (instead of noise), and each is trained with the drifting loss toward the target domain.
Cycle consistency couples the two mappings, and both are optimized non-adversarially.
However, as in conditional GANs~\cite{isola2017image, almahairi2018augmented}, enforcing round-trip reconstruction induces a one-to-one mapping, where random input noise is ignored.

To enable multiple translations from a single input, we present \mbox{CycleDrift-Z}. For each direction, a latent code indexes a discrete codebook to condition the generator. A lightweight encoder (trained via a latent loss) recovers this code from the input and translation so the generator cannot ignore it, while the reverse encoder predicts the code needed for cycle reconstruction. Since the encoders predict directly over the discrete prior's support, CycleDrift-Z avoids the discriminators and regularizations continuous approaches require to match a Gaussian prior~\cite{almahairi2018augmented, bicyclegan, lee2018drit}, yet code interpolation still yields plausible intermediate styles.

\pgfdeclareplotmark{cdstar}{%
  \pgfpathmoveto{\pgfpointpolar{90}{1.35\pgfplotmarksize}}\pgfpathlineto{\pgfpointpolar{126}{0.54\pgfplotmarksize}}%
  \pgfpathlineto{\pgfpointpolar{162}{1.35\pgfplotmarksize}}\pgfpathlineto{\pgfpointpolar{198}{0.54\pgfplotmarksize}}%
  \pgfpathlineto{\pgfpointpolar{234}{1.35\pgfplotmarksize}}\pgfpathlineto{\pgfpointpolar{270}{0.54\pgfplotmarksize}}%
  \pgfpathlineto{\pgfpointpolar{306}{1.35\pgfplotmarksize}}\pgfpathlineto{\pgfpointpolar{342}{0.54\pgfplotmarksize}}%
  \pgfpathlineto{\pgfpointpolar{18}{1.35\pgfplotmarksize}}\pgfpathlineto{\pgfpointpolar{54}{0.54\pgfplotmarksize}}%
  \pgfpathclose\pgfusepathqfillstroke}
\begin{figure}
    \centering
    \definecolor{cdrift}{HTML}{D62727}%
    \definecolor{cdiff}{HTML}{223FA8}%
    \definecolor{cturbo}{HTML}{3FA198}%
    \definecolor{cgan}{HTML}{2C7F19}%
    \begin{tikzpicture}
        \begin{axis}[
          width=\linewidth, height=0.75\linewidth,
          xmode=log, log basis x=10,
          xlabel={Generation latency (s, log-scale $\downarrow$)},
          ylabel={Image realism (CMMD $\downarrow$)},
          xlabel style={font=\footnotesize}, ylabel style={font=\footnotesize},
          tick label style={font=\footnotesize},
          xmin=0.002, xmax=40, ymin=0.0, ymax=3.1,%
          axis lines=left, axis line style={black!45},
          xtick={0.01,0.1,1,10}, xticklabels={$0.01$,$0.1$,$1$,$10$},
          minor x tick num=0, xminorticks=false,
          ytick={0,0.5,1.0,1.5,2.0,2.5,3.0}, yticklabels={$0.0$,$0.5$,$1.0$,$1.5$,$2.0$,$2.5$,$3.0$},%
          grid=both,
          major grid style={draw=black!12, dashed, line width=0.35pt},
          minor grid style={draw=black!6, dotted, line width=0.25pt},
          legend style={at={(0.98,0.96)}, anchor=north east, legend columns=1,
                        font=\footnotesize, fill=white, draw=black!25,
                        rounded corners=2pt, inner sep=2pt, inner xsep=6pt, row sep=-1.5pt,
                        /tikz/every even column/.append style={column sep=3.5pt,
                                                                anchor=mid west}},
          legend cell align=left,
          legend image code/.code={\draw[#1] plot coordinates {(0.08cm,0cm)};},
        ]
        \fill[black, fill opacity=0.09]%
          (axis cs:0.0038,3.1) -- (axis cs:0.0038,2.407) -- (axis cs:0.0823,2.128)
          -- (axis cs:9.004,0.794) -- (axis cs:40,0.794) -- (axis cs:40,3.1) -- cycle;
        \addplot[dashed, black!65, line width=0.8pt, forget plot]
          coordinates {(0.0038,2.407) (0.0823,2.128) (9.004,0.794)};

        \addplot[draw=cdrift, opacity=0.45, line width=0.9pt, forget plot]
          coordinates {(0.0304,0.397) (0.0304,1.558)};
        \addplot[only marks, mark=cdstar, mark size=1.3pt, draw=cdrift, fill=cdrift, opacity=0.45, forget plot]
          coordinates {(0.0304,0.397) (0.0304,0.494) (0.0304,0.453) (0.0304,0.669) (0.0304,1.222) (0.0304,1.558)};

        \addplot[draw=cdiff, opacity=0.45, line width=0.9pt, forget plot]
          coordinates {(9.004,0.384) (9.004,1.686)};
        \addplot[only marks, mark=square*, mark size=1.2pt, draw=cdiff, fill=cdiff, opacity=0.45, forget plot]
          coordinates {(9.004,0.484) (9.004,0.384) (9.004,0.451) (9.004,0.486) (9.004,1.274) (9.004,1.686)};

        \addplot[draw=cturbo, opacity=0.45, line width=0.9pt, forget plot]
          coordinates {(0.0823,1.283) (0.0823,2.819)};
        \addplot[only marks, mark=triangle*, mark size=1.5pt, mark options={rotate=180},
                  draw=cturbo, fill=cturbo, opacity=0.45, forget plot]
          coordinates {(0.0823,2.516) (0.0823,1.564) (0.0823,1.842) (0.0823,1.283) (0.0823,2.819) (0.0823,2.743)};

        \addplot[draw=cgan, opacity=0.45, line width=0.9pt, forget plot]
          coordinates {(0.0038,1.654) (0.0038,2.858)};
        \addplot[only marks, mark=*, mark size=1.3pt, draw=cgan, fill=cgan, opacity=0.45, forget plot]
          coordinates {(0.0038,2.828) (0.0038,2.033) (0.0038,2.237) (0.0038,1.654) (0.0038,2.858) (0.0038,2.834)};

        \addplot[only marks, mark=cdstar, mark size=3.3pt, draw=black, fill=cdrift, line width=0.6pt]
          coordinates {(0.0304,0.799)};                        \addlegendentry{\textbf{CycleDrift}}
        \addplot[only marks, mark=square*,   mark size=3.0pt, draw=black, fill=cdiff, line width=0.6pt]
          coordinates {(9.004,0.794)};                         \addlegendentry{CycleDiff}
        \addplot[only marks, mark=triangle*, mark size=3.7pt, mark options={rotate=180},
                  draw=black, fill=cturbo, line width=0.6pt]
          coordinates {(0.0823,2.128)};                        \addlegendentry{CycleGAN-Turbo}
        \addplot[only marks, mark=*,         mark size=3.3pt, draw=black, fill=cgan, line width=0.6pt]
          coordinates {(0.0038,2.407)};                        \addlegendentry{CycleGAN}
        \end{axis}
    \end{tikzpicture}
    \caption{\textbf{Drifting enables efficient, adversarial-free image translation.} Mean CMMD over six translation tasks on AFHQ and CelebA-HQ (faint markers denote individual tasks) versus generation latency. Existing methods form a speed--realism Pareto frontier (dashed) dominating the shaded region. CycleDrift breaks past it, matching CycleDiff's realism at $296\times$ lower latency.}
    \label{fig:teaser}
\end{figure}
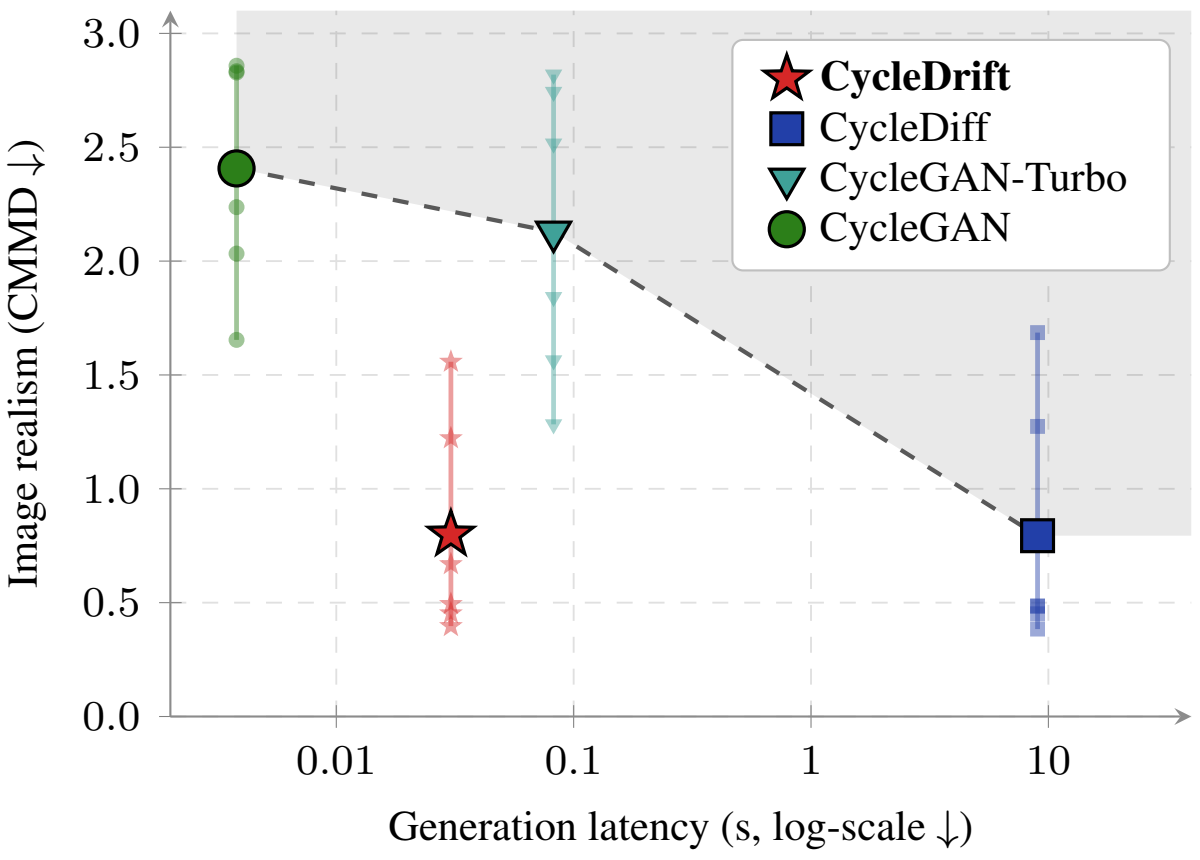
    
Experiments on AFHQ and CelebA-HQ demonstrate \mbox{CycleDrift} matches the realism of the state-of-the-art diffusion translator CycleDiff while being $296\times$ faster (\cref{fig:teaser}). Human evaluation confirms this parity, also showing \mbox{CycleDrift} is preferred over the other baselines (\cref{sec:user_study}). Furthermore, we show that \mbox{CycleDrift-Z} enables diverse, code-consistent outputs with no penalty in quality or speed.

Overall, our contributions are threefold:

\begin{itemize}
    \item To the best of our knowledge, CycleDrift is the first general application of drifting to unpaired image translation. Its single-step generators train from scratch, non-adversarially, with end-to-end cycle consistency, a combination unavailable to prior GAN or diffusion methods.
    \item We propose CycleDrift-Z for multimodal translation by conditioning the generator on discrete latent codes that encoders recover directly, avoiding the discriminators and regularization of prior continuous approaches.
    
    \item We demonstrate that CycleDrift substantially improves the speed--realism trade-off, matching the realism of the diffusion-based baseline (requiring no pretrained generator) while translating over two orders of magnitude faster.

\end{itemize}
\section{Related Work}
\label{sec:related_work}

\noindent \textbf{Unpaired Image Translation.}
Pix2Pix~\cite{isola2017image} established image-to-image translation as conditional generation from aligned image pairs, and CycleGAN~\cite{zhu2017unpaired} extended it to the unpaired setting, where such pairs are unavailable. Without paired supervision, an adversarial loss~\cite{goodfellow2014generative} aligns translated images with the target distribution but leaves input--output correspondence underconstrained. CycleGAN resolves this ambiguity by jointly training forward and backward generators with cycle consistency, requiring each translated image to be mapped back to its original input. Subsequent methods either combine this constraint with a shared latent space~\cite{liu2017unit} or replace it with a one-sided patch-wise contrastive loss~\cite{park2020cut}, yet all still rely on adversarial training.

\smallskip \noindent \textbf{Multimodal Image Translation.}
Standard unpaired methods learn a deterministic mapping, whereas many translation tasks are inherently one-to-many, as a single shoe sketch may correspond to shoes of diverse colors and textures. Simply injecting random noise does not resolve this limitation: prior work shows that generators learn to ignore it in both paired and unpaired settings~\cite{isola2017image, almahairi2018augmented}. Multimodal methods instead condition the generator on an explicit latent code that must be reflected in the output. BicycleGAN~\cite{bicyclegan} enforces this for paired data by reconstructing the code from the translated image. In the unpaired setting, MUNIT~\cite{huang2018munit} and DRIT~\cite{lee2018drit} disentangle content from style, whereas Augmented CycleGAN~\cite{almahairi2018augmented} incorporates latent variables into the cycle. StarGAN~v2~\cite{choi2020starganv2} further generalizes style codes to multiple domains. Unlike these methods, which rely on continuous Gaussian latents often under KL or adversarial penalties~\cite{bicyclegan, lee2018drit, almahairi2018augmented}, \mbox{CycleDrift-Z} injects a discrete code via adaptive layer normalization~\cite{peebles2023scalable} and recovers it with cross-entropy, avoiding such regularization.

\smallskip \noindent \textbf{One- and Few-step Image Translation.}
Diffusion models~\cite{ho2020denoising, song2020score} have emerged as an alternative to GANs, but enforcing cycle consistency on them requires backpropagating through the entire iterative sampling process, which incurs a prohibitive memory cost. Early approaches therefore avoid training image translators and instead apply pretrained diffusion models at inference, either by guiding a target-domain model with the source image~\cite{meng2022sdedit, choi2021ilvr, zhao2022egsde} or by translating through the shared latent space of two independently trained models~\cite{wu2023latent, su2023ddib}. Since these methods do not enforce cycle consistency, subsequent works leverage it to obtain trainable translators, but at the cost of reintroducing a discriminator and the training instability of adversarial objectives~\cite{salimans2016improved, arjovsky2017towards, gulrajani2017improved}. CycleDiff~\cite{cyclediff} pairs cycle consistency with a GAN loss over 100--200 sampling steps, while UNSB~\cite{kim2024unsb} cuts this to five steps by solving a sequence of adversarial Schr\"{o}dinger bridge subproblems. UniCycleFlow~\cite{zhou2026unicycleflow} achieves single-step translation via a bidirectional rectified flow trained with adversarial endpoint losses.

Other methods obtain one-step translators from large pretrained models. CycleGAN-Turbo~\cite{cycleganturbo} and CycleVAR~\cite{liu2025cyclevar} fine-tune a pretrained text-to-image model and an autoregressive model, respectively, using adversarial and cycle-consistency losses, whereas Regularized DMD~\cite{rakitin2024rdmd} and IBCD~\cite{lee2025ibcd} distill a pretrained diffusion model, with IBCD also enforcing cycle consistency. 
Moreover, Regularized DMD inherits the mode-seeking reverse KL objective of distribution matching distillation~\cite{yin2024dmd}, whose zero-forcing behavior favors fitting a subset of the target modes over covering the full target distribution~\cite{minka2005divergence}.
Conversely, CycleDrift trains one-step generators end to end from scratch by combining cycle consistency with a non-adversarial objective. Its only pretrained, frozen components are a generic autoencoder defining the generation space and a feature extractor for computing the drifting loss.

\smallskip \noindent \textbf{Drifting Models in Translation.}
Drifting models~\cite{deng2026drifting} offer non-adversarial, one-step generation through a kernel-based mean-shift field, acting as a single-step counterpart to score-based diffusion. Specifically, this field equals the score difference between Gaussian-smoothed data and generated distributions under a Gaussian kernel~\cite{lai2026unified, turan2026secretly}, an equivalence that holds approximately in high dimensions for the original Laplace kernel~\cite{lai2026unified} and extends to general characteristic kernels via a kernel-gradient formulation~\cite{estebancasadevall2026kernel}.

Drifting has been applied to paired CT denoising~\cite{wang2026rddm}, paired speech enhancement~\cite{xu2026driftse}, and unpaired speech enhancement~\cite{caviedes2026unsupervised}. Mirroring the limitation of adversarial objectives, Caviedes \etal observe that distribution matching alone underconstrains input--output alignment and introduce auxiliary encoders to tie outputs to inputs. For unpaired image translation, DMF~\cite{kazanskii2026friction} adds a scheduled friction coefficient but relies on a frozen, dataset-specific adversarial latent autoencoder~\cite{pidhorskyi2020alae} with no explicit correspondence term. In contrast, \mbox{CycleDrift} requires no dataset-specific generative latent space and incorporates cycle consistency to further preserve input--output correspondence.

\section{Methodology}
\label{sec:methodology}

\subsection{Preliminary: Drifting Models} \label{sec:drifting}

Drifting models~\cite{deng2026drifting} train a one-step generator $F$ that maps noise $\epsilon \sim p_{\text{prior}}$ to the pushforward $q = F_{\#}p_{\text{prior}}$, which approximates a target distribution $p$. 
Instead of iterating at inference, drifting shifts sample transport to training, evolving each generated sample $y = F(\epsilon)$ under the drifting field
\begin{equation} \label{eq:drift_field}
    V_{p,q}(y) = V_p^+(y) - V_q^-(y).
\end{equation}
Here, $V_p^+(y)$ attracts $y$ toward $p$, while $V_q^-(y)$ repels $y$ from the current generated distribution $q$, discouraging mode collapse. This drifting field vanishes when $q = p$, making the target distribution an equilibrium of the dynamics. Training regresses each generated sample onto its drifted value:
\begin{equation} \label{eq:drift_loss}
    \mathcal{L}_{\text{drift}} = \mathbb{E}_{y \sim q}\Big[ \big\| y - \operatorname{sg}\big(y + V_{p,q}(y)\big) \big\|^2 \Big],
\end{equation}
where $\operatorname{sg}(\cdot)$ denotes the stop-gradient operator.

We follow the design choices of Deng~\etal~\cite{deng2026drifting} and instantiate both terms as kernel-weighted mean-shift vectors, 
\begin{equation}\label{eq:vector_fields}
    \begin{aligned}
        V_p^+(y) &:= \frac{\mathbb{E}_{y^+ \sim p}\left[K(y, y^+)(y^+ - y)\right]}{\mathbb{E}_{y^+ \sim p}\left[K(y, y^+)\right]}, \\
        V_q^-(y) &:= \frac{\mathbb{E}_{y^- \sim q}\left[K(y, y^-)(y^- - y)\right]}{\mathbb{E}_{y^- \sim q}\left[K(y, y^-)\right]},
    \end{aligned}
\end{equation}
with the Laplace kernel
\begin{equation} \label{eq:kernel}
    K(u, v) = \exp\left(-\frac{1}{\tau}\|u - v\|\right).
\end{equation}
The temperature $\tau > 0$ sets the kernel bandwidth, the distance scale at which two samples are considered neighbors. 

In practice, the drifting loss is computed in the feature space of a frozen encoder $\phi$, replacing $p$ and $q$ by their pushforwards under $\phi$. Details are provided in \cref{sec:experiment_setup}.

\subsection{CycleDrift: Unpaired Translation} \label{sec:cycledrift}

We seek mappings between two image domains $X$ and $Y$, given by $F_{XY}: X \to Y$ and $F_{YX}: Y \to X$, learned from unpaired samples of the distributions $p_X$ and $p_Y$. Considering the $X \to Y$ direction, a natural way to adapt drifting models to translation is to define $p_{\text{prior}}$ as the product distribution $p_X \otimes \mathcal{N}(0, I)$ by concatenating the input and noise channel-wise. However, this has negligible effect on output quality and diversity, as observed in prior work~\cite{isola2017image, almahairi2018augmented} and verified in \cref{sec:ablations}. We therefore omit the noise term, which simplifies the design. The prior and target become $p_{\text{prior}} = p_X$ and $p = p_Y$, with generator $F = F_{XY}$. 
We write $\mathcal{L}_{\text{drift}}^{X \to Y}$ for \cref{eq:drift_loss} under this instantiation, while exchanging the roles of $X$ and $Y$ yields the reverse loss $\mathcal{L}_{\text{drift}}^{Y \to X}$. The same convention applies to all losses below.

\begin{figure}[b]
  \centering
  \setlength{\tabcolsep}{1pt}
  \renewcommand{\arraystretch}{1.1}
  \small
  \begin{tabular}{ccccc}
    Input & GAN & CycleGAN & Drifting & CycleDrift \\[1pt]
    \includegraphics[width=.185\columnwidth]{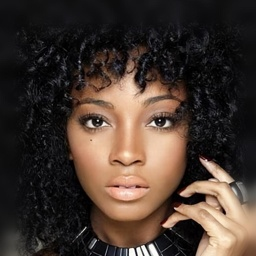} &
    \includegraphics[width=.185\columnwidth]{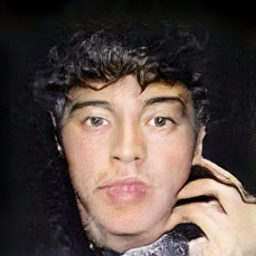} &
    \includegraphics[width=.185\columnwidth]{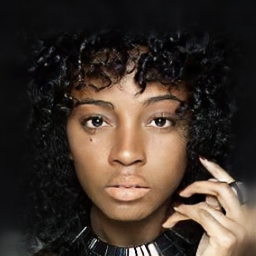} &
    \includegraphics[width=.185\columnwidth]{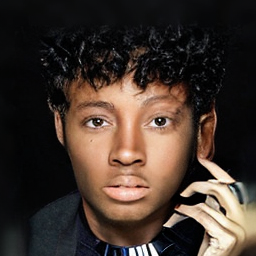} &
    \includegraphics[width=.185\columnwidth]{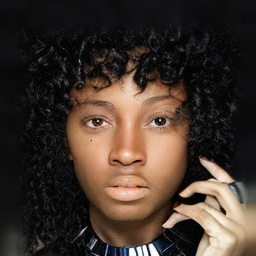} \\
    \includegraphics[width=.185\columnwidth]{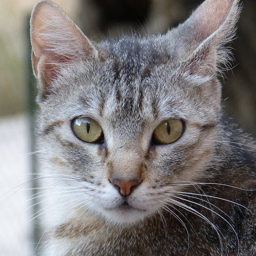} &
    \includegraphics[width=.185\columnwidth]{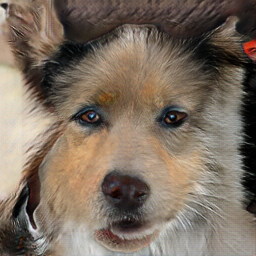} &
    \includegraphics[width=.185\columnwidth]{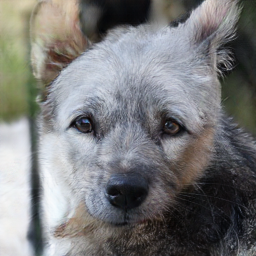} &
    \includegraphics[width=.185\columnwidth]{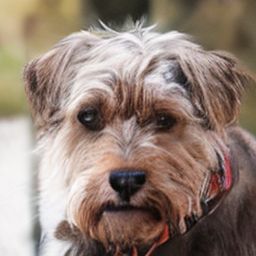} &
    \includegraphics[width=.185\columnwidth]{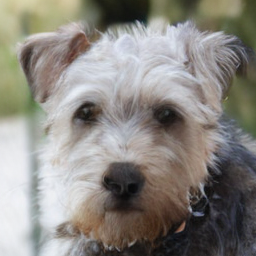} \\
  \end{tabular}
  \caption{\textbf{Cycle consistency: adversarial vs.\ drifting.}
  Adversarial models use the CycleGAN architecture~\cite{zhu2017unpaired}; drifting ones, ours. GAN and Drifting are trained without cycle consistency ($\mathcal{L}_{\text{cyc}}$), CycleGAN and CycleDrift with it. Without $\mathcal{L}_{\text{cyc}}$, GAN loses input identity, while Drifting preserves most of the structure. Adding $\mathcal{L}_{\text{cyc}}$ further improves it in both (e.g., hair, collar, fur).}
  \label{fig:cycle_motivation}
\end{figure}

\begin{figure}[tb]
  \centering
  \includegraphics[width=\linewidth, trim=10 5 3 0, clip]{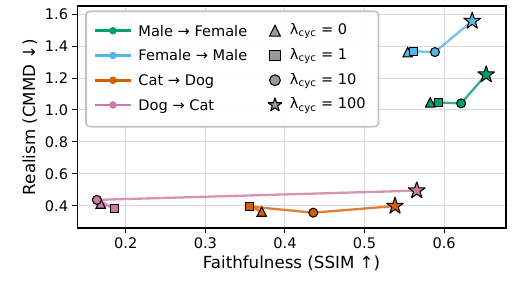}
  \caption{\textbf{Cycle consistency trades realism for faithfulness.} Without cycle loss ($\lambda_{\text{cyc}} = 0$), realism improves slightly, but faithfulness drops, especially on animal translation (Cat $\leftrightarrow$ Dog).}
  \label{fig:cycle_tradeoff}
\end{figure}

Interestingly, drifting provides a useful signal for unpaired translation even without explicit constraints. Unlike GANs, which produce outputs unrelated to the source, drifting naturally retains key visual attributes (\cref{fig:cycle_motivation}). We conjecture this stems from the feature extractor used to compute the drifting field, which attracts a generated sample toward target images semantically similar to the input. However, since drifting only enforces distribution matching, it cannot guarantee complete input preservation. We therefore incorporate the cycle consistency loss~\cite{zhu2017unpaired} as a regularizer:
\begin{equation} \label{eq:cycle}
    \mathcal{L}_{\text{cyc}}^{X \to Y} = \; \mathbb{E}_{x \sim p_X}\!\big[\left\|F_{YX}(F_{XY}(x)) - x\right\|_1\big],
\end{equation}
and apply it across both directions to obtain CycleDrift:
\begin{equation} \label{eq:cycledrift}
\mathcal{L}_\text{cyc-drift}
  = \mathcal{L}_\text{drift}^{X \to Y}
  + \mathcal{L}_\text{drift}^{Y \to X}
  + \lambda_\text{cyc} \, (\mathcal{L}_\text{cyc}^{X \to Y} + \mathcal{L}_\text{cyc}^{Y \to X}),
\end{equation}
where $\lambda_\text{cyc} \ge 0$ weights cycle consistency. Mirroring the perception--distortion trade-off~\cite{blau2018perception}, it balances realism against faithfulness and is particularly important for source preservation when domains differ substantially (\cref{fig:cycle_tradeoff}).

\begin{figure*}[t]
\centering
\definecolor{fxblue}{HTML}{CADEF6}%
\definecolor{fxenc}{HTML}{BAB4EF}%
\definecolor{fxgrey}{HTML}{EAEAEA}%
\definecolor{fxlav}{HTML}{E8DCF1}%
\definecolor{fxwarm}{HTML}{FBEBD0}%
\definecolor{fxviol}{HTML}{8D5DD6}%
\resizebox{\textwidth}{!}{%
\def\fxcover#1{\settowidth{\dimen0}{\includegraphics{#1}}\settoheight{\dimen2}{\includegraphics{#1}}%
  \ifdim\dimen0>\dimen2 \includegraphics[height=20mm]{#1}\else\includegraphics[width=20mm]{#1}\fi}%
\begin{tikzpicture}[
  font=\small,
  line join=round,
  img/.style={draw=black!30, line width=0.5pt, inner sep=0pt, rounded corners=1.2mm, minimum width=20mm, minimum height=20mm,%
              path picture={\node at (path picture bounding box.center) {\fxcover{#1}};}},
  blk/.style={rounded corners=2.2mm, fill opacity=0.7, text opacity=1, minimum height=11mm, minimum width=14mm,
              align=center, inner sep=2pt},
  gen/.style={blk, fill=fxblue, minimum width=22mm},
  frz/.style={blk, fill=fxgrey, text=black!80, minimum width=19mm},
  phinet/.style={frz, minimum width=9mm, minimum height=7mm, rounded corners=1.8mm, inner sep=1pt, font=\large},
  lat/.style={blk, fill=fxwarm, minimum width=10mm, minimum height=10mm, rounded corners=1.8mm, font=\large},
  sty/.style={lat, fill=fxlav},
  enc/.style={blk, fill=fxenc, minimum width=15mm},
  catv/.style={circle, draw=fxviol, line width=0.7pt, minimum size=6.2mm, inner sep=0pt,
              append after command={\pgfextra{\draw[fxviol, line width=0.7pt] (\tikzlastnode.north) -- (\tikzlastnode.south)
                                                              (\tikzlastnode.west) -- (\tikzlastnode.east);}}},
  pill/.style={draw=black!65, dash pattern=on 2pt off 1.6pt, line width=0.5pt, rounded corners=2.9mm, fill=white,
               minimum height=6.0mm, minimum width=10mm, inner sep=2pt, inner xsep=3pt, font=\small},%
  vpill/.style={pill, draw=fxviol, text=fxviol},
  ar/.style={-{Latex[length=1.9mm,width=1.5mm]}, line width=0.6pt, draw=black!80},
  var/.style={-{Latex[length=2.1mm,width=1.7mm]}, line width=0.8pt, draw=fxviol},
  los/.style={dash pattern=on 2pt off 1.6pt, line width=0.5pt, draw=black!70},
  vlos/.style={los, line width=0.6pt, draw=fxviol},
  lbl/.style={font=\scriptsize, inner sep=2pt, text=black!85},
  mlbl/.style={lbl, font=\small},
  badge/.style={inner sep=0pt, anchor=center}
]
\begin{scope}[yshift=-0.5mm]%
\node[img=male] (src)  at (1.0,0)   {};%
\node[frz] (venc) at (3.525,0)    {SD-VAE\\encoder};%
\node[lat] (x)    at (5.55,0)   {$x$};
\node[gen] (Fxy)  at (8.5,0)    {Generator\\$F_{XY}$};
\node[lat] (yh)   at (14.05,0)  {$\hat{y}$};
\node[frz] (vdec) at (16.075,0)   {SD-VAE\\decoder};%
\node[img=female] (out)   at (18.60,0)  {};%
\coordinate (bx) at (6.6,0);%
\node[mlbl, anchor=south] at ([yshift=0.0mm]x.north) {$x \sim p_X$};%
\end{scope}%

\draw[ar] (src)  -- (venc);
\draw[ar] (venc) -- (x);
\draw[ar] (x)    -- (Fxy);
\draw[ar] (Fxy)  -- (yh);
\draw[ar] (yh)   -- (vdec);
\draw[ar] (vdec) -- (out);
\fill (bx) circle (1.4pt);

\node[phinet, minimum width=8mm] (phib) at (14.87,-2.80) {$\phi$};%
\node[pill, minimum width=9mm]   (Ld)   at (16.15,-2.80) {$\mathcal{L}_{\text{drift}}^{X \to Y}$};%
\node[phinet, minimum width=8mm] (phia) at (17.42,-2.80) {$\phi$};%
\begin{scope}[transparency group, opacity=0.7]%
  \draw[fill=fxwarm, draw=white, line width=0.9pt, rounded corners=1.8mm] (15.40,-4.55) rectangle (16.40,-3.55);%
  \draw[fill=fxwarm, draw=white, line width=0.9pt, rounded corners=1.8mm] (15.28,-4.67) rectangle (16.28,-3.67);%
  \draw[fill=fxwarm, draw=white, line width=0.9pt, rounded corners=1.8mm] (15.16,-4.79) rectangle (16.16,-3.79);%
  \draw[fill=fxwarm, draw=white, line width=0.9pt, rounded corners=1.8mm] (15.04,-4.91) rectangle (16.04,-3.91);%
\end{scope}
\node[minimum width=10mm, minimum height=10mm, inner sep=0pt, font=\large] (Sr) at (15.54,-4.41) {$y^+$};%
\node[mlbl, anchor=north] at (15.5,-4.89) {$y^+ \sim p_Y$};%
\begin{scope}[transparency group, opacity=0.7]%
  \draw[fill=fxwarm, draw=white, line width=0.9pt, rounded corners=1.8mm] (18.48,-4.55) rectangle (19.48,-3.55);%
  \draw[fill=fxwarm, draw=white, line width=0.9pt, rounded corners=1.8mm] (18.36,-4.67) rectangle (19.36,-3.67);%
  \draw[fill=fxwarm, draw=white, line width=0.9pt, rounded corners=1.8mm] (18.24,-4.79) rectangle (19.24,-3.79);%
  \draw[fill=fxwarm, draw=white, line width=0.9pt, rounded corners=1.8mm] (18.12,-4.91) rectangle (19.12,-3.91);%
\end{scope}
\node[minimum width=10mm, minimum height=10mm, inner sep=0pt, font=\large] (Sg) at (18.62,-4.41) {${y}^-$};%
\node[mlbl, anchor=north east, inner xsep=0pt] at (19.48,-4.89) {${y}^- \!\!\sim \!(F_{XY})_{\#}p_X \mathbin{\textcolor{fxviol}{\!\!\otimes\!}} \textcolor{fxviol}{p_Z}$};%
\fill (14.05,-2.80) circle (1.4pt);%
\draw[ar]  (14.05,-2.80) -- (phib.west);%
\draw[los] (phib.east) -- (Ld.west);
\draw[los] (Ld.east) -- (phia.west);%
\draw[ar]  (16.40,-4.23) -| ([xshift=-1.5mm]phia.south);%
\draw[ar]  (18.12,-4.23) -| ([xshift=1.5mm]phia.south);%

\node[gen]  (Fyx)  at (8.5,-5.55)  {Generator\\$F_{YX}$};%
\node[lat]  (xhat) at (5.55,-5.55) {$\hat{x}$};%
\node[pill] (Lcyc) at (5.55,-2.80) {$\mathcal{L}_{\text{cyc}}^{X \to Y}$};%
\draw[ar]  (yh.south) |- (Fyx.east);
\draw[ar]  (Fyx.west) -- (xhat.east);
\draw[los] (x.south) -- (Lcyc.north);
\draw[los] (Lcyc.south) -- (xhat.north);

\begin{scope}[xshift=-3.5mm]  
\begin{scope}[draw=fxviol, line width=0.9pt, dash pattern=on 4.2pt off 2.6pt, rounded corners=2.6mm]
  \draw (8.24,-0.875) -- (7.75,-0.875) -- (7.75,-2.80);  
  \draw (8.24,-4.725) -- (7.75,-4.725) -- (7.75,-2.80); 
  \draw (8.64,-0.875) -- (13.88,-0.875) -- (13.88,-2.80);   
  \draw (8.64,-4.725) -- (13.88,-4.725) -- (13.88,-2.80); 
\end{scope}
\node[font=\footnotesize\bfseries, text=fxviol, fill=white, inner xsep=2.5pt, inner ysep=1pt] at (10.815,-0.875) {CycleDrift-Z}; 
\end{scope}%
\begin{scope}[xshift=-4.1mm]  
\node[sty]  (zy)  at (8.5,-1.7)    {$z_y$};
\node[mlbl, anchor=north] at ([yshift=-0.3mm]zy.south) {$z_y \sim p_Z$};%
\node[pill, minimum width=8mm] (Llat) at (9.875,-1.7) {$\mathcal{L}_{\text{lat}}^{X \to Y}$};%
\node[sty]  (lyh) at (11.25,-1.7)  {$\hat{l}_y$};   
\node[enc]  (EY)  at (13.0,-1.7)   {Encoder\\$E_Y$};
\node[catv, minimum size=3.8mm] (cb)  at (13.0,-2.80)  {};  
\node[enc]  (EX)  at (13.0,-3.90)   {Encoder\\$E_X$};%
\node[sty]  (zx)  at (8.5,-3.90)    {$\hat{z}_x$};%
\node[sty]  (lxh) at (11.25,-3.90)  {$\hat{l}_x$};  
\draw[var] (zy.north) -- node[lbl, right, text=black, yshift=-1.4mm] {} (zy.north |- Fxy.south);
\draw[var] (zx.south) -- node[lbl, right, text=black, yshift=1.4mm] {} (zx.south |- Fyx.north); 
\draw[los]  (zy.east)   -- (Llat.west);%
\draw[los]  (Llat.east) -- (lyh.west);%
\draw[var]  (EY.west)   -- (lyh.east);%
\draw[var] (bx) |- (cb.west);
\draw[var] (yh.south |- cb.east) -- (cb.east);%
\draw[var] (cb.north) -- (EY.south);
\draw[var] (cb.south) -- (EX.north);
\draw[var] (EX.west) -- (lxh.east);%
\draw[var] (lxh.west) -- node[lbl, above=-0.3mm, text=black] {argmax} (zx.east);%
\end{scope}%

\foreach \n in {Fxy,Fyx,EX,EY} {\node[badge] at ([shift={(-1.3mm,-0.45mm)}]\n.north east) {\small\fireicon};}
\foreach \n in {venc,vdec}     {\node[badge] at ([shift={(-1.3mm,-0.45mm)}]\n.north east) {\small\iceicon};}
\foreach \n in {phia,phib}     {\node[badge] at ([shift={(-1.1mm,-0.4mm)}]\n.north east) {\footnotesize\iceicon};}

\begin{scope}[shift={(0.441,-4.858)}]%
  \draw[ar]  (-0.3,2.6) -- (0.3,2.6);   \node[lbl, font=\small, anchor=west] at (0.48,2.6)  {CycleDrift and CycleDrift-Z};%
  \draw[var] (-0.3,2.08) -- (0.3,2.08); \node[lbl, font=\small, anchor=west] at (0.48,2.08) {CycleDrift-Z only};%
  \node[badge] at (0,1.56) {\small\fireicon};  \node[lbl, font=\small, anchor=west] at (0.48,1.56) {Trainable};%
  \node[badge] at (0,1.04) {\small\iceicon};   \node[lbl, font=\small, anchor=west] at (0.48,1.04) {Frozen};%
  \node[catv, minimum size=3.4mm] at (0,0.52) {};  \node[lbl, font=\small, anchor=west] at (0.48,0.52) {Channel-wise concatenation};%
  \node[pill, rounded corners=2mm, minimum width=6mm, minimum height=3.6mm, inner sep=1pt] at (0,0) {$\mathcal{L}$};
  \node[lbl, font=\small, anchor=west] at (0.48,0) {Loss term};%
\end{scope}
\end{tikzpicture}}
\caption{\textbf{CycleDrift and its extension CycleDrift-Z.}
Training uses pre-encoded SD-VAE latents; the frozen SD-VAE is only needed at inference.
$F_{XY}$ translates $x \sim p_X$ into $\hat y$. $\mathcal{L}_{\text{drift}}^{X \to Y}$ is computed in the feature space of a frozen extractor $\phi$ over batches of target samples $y^+ \sim p_Y$ (attraction) and generated samples $y^- \sim (F_{XY})_{\#}p_{\text{prior}}$ (repulsion). $F_{YX}$ reconstructs $\hat x$ and is trained with the cycle-consistency loss $\mathcal{L}_{\text{cyc}}^{X \to Y}$.
CycleDrift-Z (\textcolor{fxviol}{\textbf{purple}}) adds a discrete code $z_y \sim p_Z$ that conditions $F_{XY}$. Given $(x, \hat{y})$, $E_Y$ predicts logits $\hat l_y$ supervised with $z_y$ ($\mathcal{L}_{\text{lat}}^{X \to Y}$), while $E_X$ infers the code $\hat z_x$ (via Gumbel-Softmax during training; $\arg\max$ at inference) needed for $F_{YX}$ to recover $\hat{x}$. We illustrate one sample through the forward cycle $X \to Y \to X$; the reverse cycle $Y \to X \to Y$ is trained analogously and jointly.}
\label{fig:method}
\end{figure*}
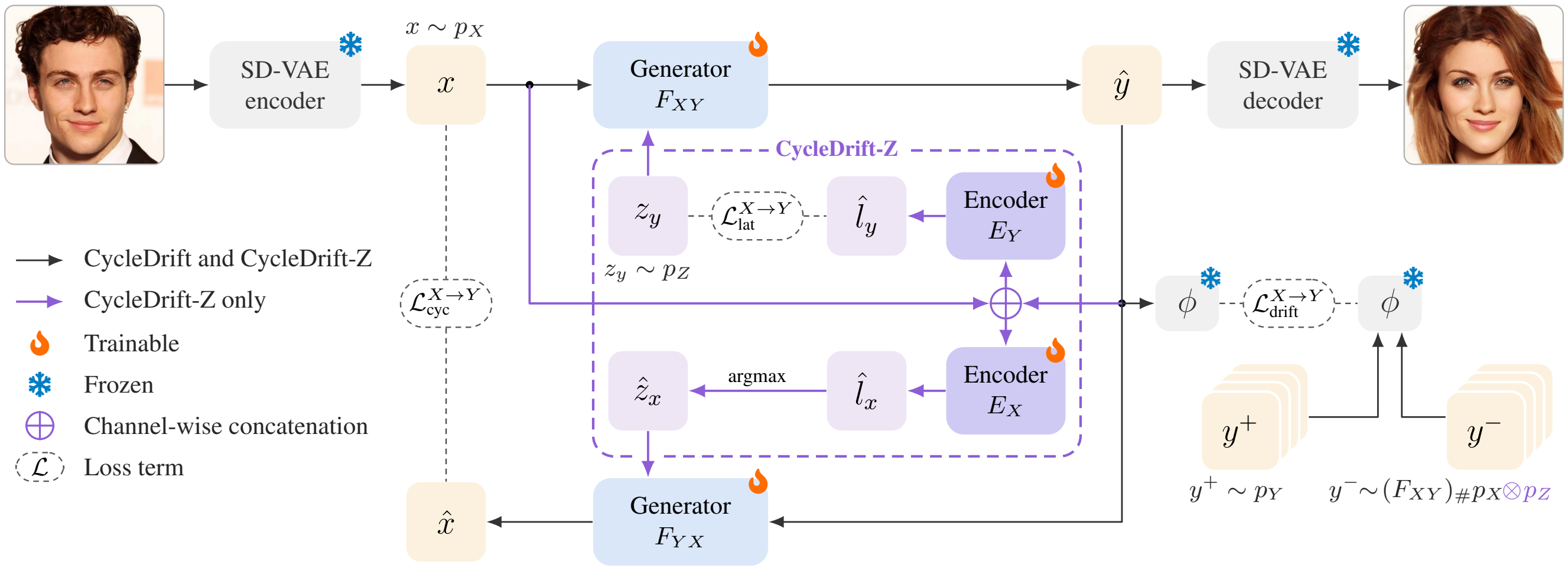

Our generators operate in the latent space of SD-VAE~\cite{rombach2022high}, and we treat $X$ and $Y$ as already encoded, i.e., as distributions over latents, so that $\mathcal{L}_{\text{cyc-drift}}$ is computed in latent space. As in~\cite{deng2026drifting}, the formulation is agnostic to the choice of feature extractor: $\phi$ only needs to map to a feature space where distances are meaningful. It can be either (i)~a latent-space extractor applied directly to generator outputs, or (ii)~a pixel-space extractor applied after the SD-VAE decoder. By default we use (i), and ablate (ii) in \cref{sec:ablations}.

\subsection{CycleDrift-Z: Multimodal Translation} \label{sec:cycledrift_z}

Many image-to-image tasks are inherently multimodal (e.g., a short-haired person can validly map to multiple outputs with varying hair colors, styles, or lengths), whereas \mbox{CycleDrift} produces a single, deterministic output per input. Since its generators easily disregard naively injected noise (\cref{sec:cycledrift}), we instead introduce an auxiliary latent code that must be recoverable from the input--output pair. This recoverability constraint prevents the model from ignoring the latent, forcing the generator to rely on the code to synthesize diverse outputs. Specifically, we extend \mbox{CycleDrift} to \mbox{CycleDrift-Z} by conditioning on discrete codes $z \in Z$ drawn from a uniform prior $p_Z=\mathcal{U}(Z)$. Each code indexes a learned codebook $W=\{w_1,\dots,w_C\}$ of $C$ embeddings (one codebook per translation direction), which are injected into the generator via adaptive layer normalization (adaLN)~\cite{peebles2023scalable}. Consequently, the generator takes pairs $(x,z)$ under the joint prior $p_{\text{prior}}=p_X\otimes p_Z$, defining $F_{XY}: X \times Z \to Y$ and analogously $F_{YX}: Y \times Z \to X$.

For the translation $X \to Y$, we draw $z_y \sim p_Z$ and an encoder $E_Y$ aims to recover it: given the input $x$ and the prediction $\hat y = F_{XY}(x, z_y)$, it predicts a categorical distribution over the codebook with logits $\hat l_y = E_Y(x, \hat y)\in\mathbb{R}^{C}$, which are scored against $z_y$ by cross-entropy (CE):
\begin{equation} \label{eq:lat}
\mathcal{L}_\text{lat}^{X \to Y}
  = \mathbb{E}_{\substack{x \sim p_X \\ z_y \sim p_Z}}\!\left[\text{CE}\big(E_Y(x, F_{XY}(x, z_y)),\, z_y\big)\right].
\end{equation}

To reconstruct the input from the generated output and close the cycle, $F_{YX}$ requires a latent code that captures the information about $x$ not retained in $\hat{y}$. We obtain this code with $E_X$, the recovery encoder of domain $X$, which predicts it as $\hat{z}_x = \arg\max \hat l_x$, where $\hat l_x = E_X(x, \hat{y}) \in \mathbb{R}^{C}$. To ensure $\hat{z}_x$ is accurate, we train $E_X$ during the reverse translation $Y \to X \to Y$ with $\mathcal{L}_\text{lat}^{Y \to X}$. Therefore, in CycleDrift-Z the cycle consistency loss (\cref{eq:cycle}) becomes
\begin{equation} \label{eq:cycle_z}
\tilde{\mathcal{L}}_\text{cyc}^{X \to Y} = \mathbb{E}_{\substack{x \sim p_X \\ z_y \sim p_Z}}\!\left[\left\|F_{YX}(F_{XY}(x,z_y), \hat z_x) - x\right\|_1\right].
\end{equation}

As the $\arg\max$ operator is non-differentiable, we use the straight-through Gumbel-Softmax estimator~\cite{jang2017categorical, maddison2017concrete} to sample the code and backpropagate through it, allowing gradients to reach $E_X$. We combine the loss terms from forward and backward directions to form the full objective:
\begin{equation} \label{eq:cycledrift_z}
\mathcal{L}_\text{cyc-drift-Z}
  = \tilde{\mathcal{L}}_\text{cyc-drift}
  + \lambda_{\text{lat}} \left(\mathcal{L}_\text{lat}^{X \to Y} + \mathcal{L}_\text{lat}^{Y \to X}\right),
\end{equation}
where $\lambda_{\text{lat}} > 0$ weights code recovery and $\tilde{\mathcal{L}}_\text{cyc-drift}$ adapts \cref{eq:cycledrift} to the code-conditioned generators and the modified cycle loss (\cref{eq:cycle_z}). At inference, we use only the generators, producing diverse outputs by sampling codes from $p_Z$.

Existing multimodal GAN translation methods typically use continuous latents from a Gaussian prior, with recovery encoders mapping to an unbounded Euclidean space. Consequently, the aggregate posterior can deviate from $\mathcal{N}(0, I)$, meaning latents fed back to complete the cycle may be out of distribution. Preventing this requires additional regularizers such as KL divergence or an adversarial latent loss~\cite{almahairi2018augmented, bicyclegan, lee2018drit}. In contrast, our encoders output logits over $C$ codebook entries, so $\arg\max$ maps predicted codes directly into $Z$, the finite support of $p_Z$, by construction. This yields a simpler design with $\mathcal{L}_{\text{lat}}$ as the sole latent objective. We compare against continuous alternatives in \cref{sec:ablations}.

CycleDrift-Z can be enabled independently for each translation direction. For a one-to-one direction (e.g., shoes to edges), we omit its codebook, recovery encoder, and latent loss; if both are one-to-one, the model reduces to our standard CycleDrift formulation (\cref{eq:cycledrift}). \cref{fig:method} shows the complete CycleDrift-Z model, where the dashed purple frame marks the components added on top of CycleDrift. To preserve visual consistency, the figure omits the tilde notation on the modified loss terms (e.g., $\mathcal{L}_{\text{cyc}}$ instead of $\tilde{\mathcal{L}}_{\text{cyc}}$).
\section{Experiments}
\label{sec:experiments}

\subsection{Experimental Setup} \label{sec:experiment_setup}

\textbf{Implementation.} We adapt the codebase of Deng \etal~\cite{deng2026drifting} to PyTorch~\cite{pytorch} and validate our implementation by re-evaluating their released ImageNet~\cite{russakovsky2015imagenet} checkpoints.
Each generator is a DiT-B/2~\cite{peebles2023scalable} with 16 register tokens~\cite{darcet2024vision} operating on $32{\times}32{\times}4$ SD-VAE latents, without class conditioning or classifier-free guidance.
As in~\cite{deng2026drifting}, we compute the drifting loss using multi-scale, multi-location features at temperatures $\tau \in \{0.02, 0.05, 0.2\}$, using their pretrained MAE-640~\cite{he2022masked} as the default feature extractor $\phi$. Because $\phi$ operates in latent space, training bypasses the SD-VAE (\cref{fig:method}) by sampling directly from pre-encoded image posteriors, substantially accelerating optimization and restricting full-resolution decoding to inference and evaluation. We compare alternative feature extractors in \cref{sec:ablations}, and provide further implementation details in \cref{sec:supp_impl}.

\smallskip \noindent \textbf{Optimization.} We train our models for 30,000 steps with AdamW~\cite{loshchilov2018decoupled} (learning rate $4{\times}10^{-4}$), $\lambda_{\text{cyc}} = 100$, and horizontal flip augmentation. For CycleDrift-Z, we set $C = 64$ latent codes and $\lambda_{\text{lat}} = 50$. All experiments run on a single NVIDIA A100 (64\,GB) GPU with gradient checkpointing~\cite{chen2016trainingdeepnetssublinear} and FlashAttention~\cite{flashattention} for memory efficiency.

\smallskip \noindent \textbf{Datasets.} We evaluate on standard translation benchmarks at $256 \times 256$ resolution: AFHQ~\cite{choi2020starganv2,karras2021starganv3} for Cat $\leftrightarrow$ Dog and Wild $\leftrightarrow$ Dog, and CelebA-HQ~\cite{karras2018progressive} for Male $\leftrightarrow$ Female. 
To assess cross-domain translation and faithfulness to ground-truth targets, we include two paired datasets while ignoring correspondences during training: Edges2Shoes~\cite{isola2017image} for Edges $\to$ Shoes (also used to illustrate multimodality in \cref{sec:qualitative}) and the satellite dataset WHU-OPT-SAR~\cite{li2022mcanet} for SAR (radar) $\to$ RGB. We follow the official splits (\cref{sec:supp_data}).

\smallskip \noindent \textbf{Evaluation.} All methods are evaluated within a unified pipeline on the test splits. To assess visual realism against target-domain samples, we compute FID~\cite{fid} and its unbiased counterpart KID (${\times}100$)~\cite{kid} on Inception-v3~\cite{inception} features. Because both metrics and our feature extractor rely on ImageNet-pretrained backbones~\cite{kynkaanniemi2023role}, we also evaluate in DINOv2~\cite{dinov2} and CLIP~\cite{radford2021learning} feature spaces using FD-DINOv2~\cite{stein2023exposing} and CMMD~\cite{jayasumana2024rethinking}. 
Source faithfulness is measured via SSIM~\cite{ssim} and DINO-Struct-Dist (DINO-S, ${\times}100$)~\cite{tumanyan2022splicing}, following the literature~\cite{cyclediff,cycleganturbo}. 
For CycleDrift-Z, we report mean realism and faithfulness over 10 random latent codes (one translation per input in each run).
Finally, following~\cite{bicyclegan,almahairi2018augmented}, we quantify output diversity using LPIPS~\cite{lpips} (with AlexNet features~\cite{alexnet}), averaging pairwise distances across 10 translations per test image.

\begin{table*}[t]
\centering
\small
\caption{\textbf{Quantitative comparison across translation tasks.} Best results in \textbf{bold}, second best \underline{underlined}.}
\label{tab:sota}
\setlength{\tabcolsep}{1.8pt}%
\renewcommand{\arraystretch}{1.12}
\setlength{\aboverulesep}{0pt}\setlength{\belowrulesep}{0pt}%
\setlength{\cmidrulekern}{1.5pt}%
\begin{tabular}{@{}l *{10}{w{c}{37.4pt}}@{}}%
\toprule
 & \multicolumn{3}{c}{Realism} & \multicolumn{2}{c}{Faithfulness} & \multicolumn{3}{c}{Realism} & \multicolumn{2}{c}{Faithfulness} \\
\cmidrule(lr){2-4} \cmidrule(lr){5-6} \cmidrule(lr){7-9} \cmidrule(lr){10-11}
Model & FID $\downarrow$ & KID $\downarrow$ & CMMD $\downarrow$ & SSIM $\uparrow$ & DINO-S $\downarrow$ & FID $\downarrow$ & KID $\downarrow$ & CMMD $\downarrow$ & SSIM $\uparrow$ & DINO-S $\downarrow$ \\
\midrule
& \multicolumn{5}{c}{Cat $\rightarrow$ Dog} & \multicolumn{5}{c}{Dog $\rightarrow$ Cat} \\%
\cmidrule(lr){2-6} \cmidrule(lr){7-11}%
CycleGAN~\cite{zhu2017unpaired} & 79.19 & 3.859 & 2.828 & \underline{0.699} & \underline{2.845} & 30.04 & 0.554 & 2.033 & \underline{0.653} & \underline{3.381} \\
CycleGAN-Turbo~\cite{cycleganturbo} & 122.74 & 8.067 & 2.516 & \textbf{0.833} & \textbf{2.155} & 107.98 & 6.856 & 1.564 & \textbf{0.863} & \textbf{1.438} \\
CycleDiff~\cite{cyclediff} & 52.78 & 1.470 & 0.484 & 0.595 & 4.133 & 26.46 & 0.362 & \textbf{0.384} & 0.603 & 4.516 \\ 
\rowcolor{gray!10}CycleDrift (Ours) & \underline{43.46} & \underline{0.776} & \underline{0.397} & 0.538 & 4.164 & \underline{26.24} & \underline{0.328} & 0.494 & 0.566 & 3.822 \\
\rowcolor{gray!10}CycleDrift-Z (Ours) & \textbf{39.87} & \textbf{0.462} & \textbf{0.334} & 0.535 & 4.399 & \textbf{25.78} & \textbf{0.311} & \underline{0.480} & 0.565 & 3.855 \\
\midrule[\heavyrulewidth]
& \multicolumn{5}{c}{Wild $\rightarrow$ Dog} & \multicolumn{5}{c}{Dog $\rightarrow$ Wild} \\%
\cmidrule(lr){2-6} \cmidrule(lr){7-11}%
CycleGAN~\cite{zhu2017unpaired} & 79.38 & 3.443 & 2.237 & \underline{0.683} & \underline{2.365} & 33.93 & 1.067 & 1.654 & \underline{0.672} & \underline{2.502} \\
CycleGAN-Turbo~\cite{cycleganturbo} & 98.86 & 3.309 & 1.842 & \textbf{0.798} & \textbf{1.477} & 63.73 & 2.735 & 1.283 & \textbf{0.815} & \textbf{1.218} \\
CycleDiff~\cite{cyclediff} & 51.07 & 1.261 & \underline{0.451} & 0.564 & 3.600 & 33.29 & 0.997 & \textbf{0.486} & 0.618 & 3.493 \\ 
\rowcolor{gray!10}CycleDrift (Ours) & \underline{44.75} & \underline{0.798} & 0.453 & 0.518 & 3.364 & \underline{18.53} & \underline{0.229} & 0.669 & 0.539 & 3.341 \\
\rowcolor{gray!10}CycleDrift-Z (Ours) & \textbf{39.01} & \textbf{0.350} & \textbf{0.383} & 0.505 & 3.607 & \textbf{17.73} & \textbf{0.228} & \underline{0.667} & 0.532 & 3.476 \\
\midrule[\heavyrulewidth]
& \multicolumn{5}{c}{Male $\rightarrow$ Female} & \multicolumn{5}{c}{Female $\rightarrow$ Male} \\%
\cmidrule(lr){2-6} \cmidrule(lr){7-11}%
CycleGAN~\cite{zhu2017unpaired} & 40.69 & 1.780 & 2.858 & \underline{0.802} & \underline{2.240} & 54.76 & 2.928 & 2.834 & \textbf{0.807} & \textbf{2.920} \\
CycleGAN-Turbo~\cite{cycleganturbo} & 42.65 & 2.410 & 2.819 & \textbf{0.841} & \textbf{1.606} & 59.67 & 3.680 & 2.743 & \underline{0.802} & \underline{3.047} \\
CycleDiff~\cite{cyclediff} & 34.68 & 1.303 & \underline{1.274} & 0.742 & 2.644 & 36.47 & 1.157 & 1.686 & 0.689 & 3.763 \\ 
\rowcolor{gray!10}CycleDrift (Ours) & \underline{24.90} & \underline{0.256} & \textbf{1.222} & 0.653 & 3.556 & \underline{27.70} & \textbf{0.315} & \textbf{1.558} & 0.635 & 4.051 \\
\rowcolor{gray!10}CycleDrift-Z (Ours) & \textbf{24.62} & \textbf{0.237} & 1.278 & 0.651 & 3.571 & \textbf{27.61} & \underline{0.319} & \underline{1.606} & 0.636 & 4.042 \\
\bottomrule
\end{tabular}
\end{table*}

\smallskip \noindent \textbf{Baselines.} We benchmark against publicly available representatives across key paradigms (\cref{sec:related_work}): adversarial training from scratch (CycleGAN~\cite{zhu2017unpaired}), adversarial fine-tuning of a pretrained one-step generator (CycleGAN-Turbo~\cite{cycleganturbo}), and cycle-consistent diffusion from scratch (CycleDiff~\cite{cyclediff}). Baselines are trained using their official codebases and configurations and scored with our pipeline.

\subsection{Quantitative Results} \label{sec:quantitative}

\noindent \textbf{Realism.} CycleDrift and CycleDrift-Z obtain the best FID and KID across all six translation tasks (\cref{tab:sota}). Specifically, CycleDrift lowers FID by 28\% and 24\% relative to CycleDiff on CelebA-HQ, whereas gains on certain tasks are smaller (e.g., Dog $\to$ Cat). In CMMD, our models remain competitive overall, outperforming baselines on some datasets while trailing CycleDiff on others. Notably, CycleDrift-Z achieves realism comparable to our deterministic model and even improves upon it in certain directions (e.g., Wild $\to$ Dog). Relaxing the one-to-one constraint and encoding reconstruction information via the latents appears to help the generator better match the target distribution. This, however, comes at a modest cost to input faithfulness, reflecting a trade-off similar to the one illustrated in \cref{fig:cycle_tradeoff}.

\smallskip \noindent \textbf{Faithfulness.} Our models obtain the lowest SSIM across all translation directions. The gap relative to CycleGAN and CycleGAN-Turbo stems from input-similarity metrics inherently rewarding incomplete translations that fail to reach the target domain (\cref{sec:qualitative}). In contrast, both variants achieve faithfulness more similar to CycleDiff (the most realistic baseline), outperforming it on DINO-S in some cases (e.g., Dog $\to$ Cat). Further analysis is provided in \cref{sec:supp_quantitative}.

\smallskip \noindent \textbf{Efficiency.} \cref{tab:inference_cost} compares the inference cost of our models against the baselines at batch size 1, accounting for the full end-to-end pipeline (including autoencoders). CycleDrift requires 30.4\,ms per image, 296$\times$ and 2.7$\times$ faster than CycleDiff and CycleGAN-Turbo, respectively, while being 8$\times$ slower than CycleGAN. \mbox{CycleDrift-Z} adds only 2\% latency and 0.17\,GB of memory over \mbox{CycleDrift}, incurring negligible multimodal overhead. At over 32\,FPS, this enables real-time generation (see video in \cref{sec:supp_qualitative}).

\begin{table}[tb]
    \centering
    \footnotesize
    \caption{\textbf{Inference efficiency comparison.} \emph{Params:} generator + autoencoder. CycleGAN works in pixels; the rest in latent space.}
    \label{tab:inference_cost}
    \setlength{\tabcolsep}{3pt}
    \renewcommand{\arraystretch}{1.2}
    \setlength{\aboverulesep}{0pt}\setlength{\belowrulesep}{0pt}%
    \begin{tabular}{lccc}
    \toprule
    Model & Params (M) & Latency (ms) & VRAM (GB)\\
    \midrule
    CycleGAN~\cite{zhu2017unpaired} & 11.4 & 3.8 & 0.09 \\
    CycleGAN-Turbo~\cite{cycleganturbo} & 995.7 + 85.0 & 82.3 & 4.50 \\
    CycleDiff~\cite{cyclediff} & 170.2 + 55.3 & 9003.8 & 1.17 \\
    \rowcolor{gray!10}CycleDrift (Ours) & 85.1 + 83.7 & 30.4 & 0.88 \\
    \rowcolor{gray!10}CycleDrift-Z (Ours) & 128.9 + 83.7 & 30.9 & 1.05 \\
    \bottomrule
    \end{tabular}
\end{table}

\subsection{Qualitative Results} \label{sec:qualitative}

\begin{figure}[tb]
  \centering
  \includegraphics[width=\linewidth, trim=0 0 335 0, clip]{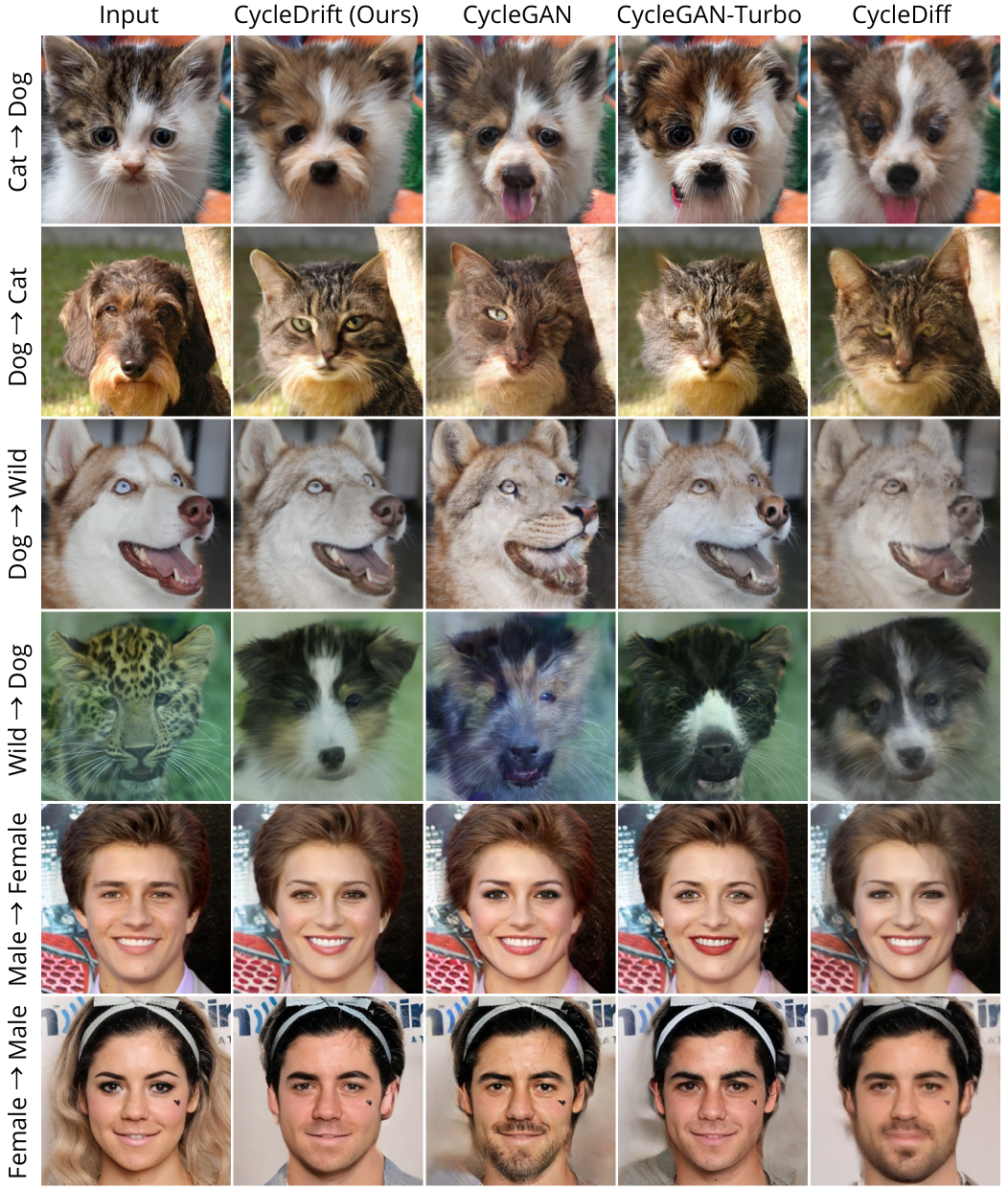}
  \caption{\textbf{Qualitative comparison across translation tasks.} First column: input image; remaining columns: output of each model.}
  \label{fig:qualitative_comparison}
\end{figure}

\noindent \textbf{Visual Comparison.} \cref{fig:qualitative_comparison} presents a comparison across all six translation tasks. CycleDrift produces target-domain images that preserve the pose, background, and coarse color layout of the input. In contrast, CycleGAN-Turbo frequently retains source structures (e.g., feline and canine traits in Cat $\to$ Dog and Dog $\to$ Cat, respectively), \mbox{CycleGAN} sometimes produces incomplete translations (like in Dog $\to$ Cat), and CycleDiff yields slightly hazier textures. Overall, CycleDrift commits to target-domain geometry more thoroughly than the baselines, which aligns with the lower faithfulness scores discussed in \cref{sec:quantitative}.

\begin{figure}[tb]
  \centering
  \includegraphics[width=\linewidth, trim=0 285 360 0, clip]{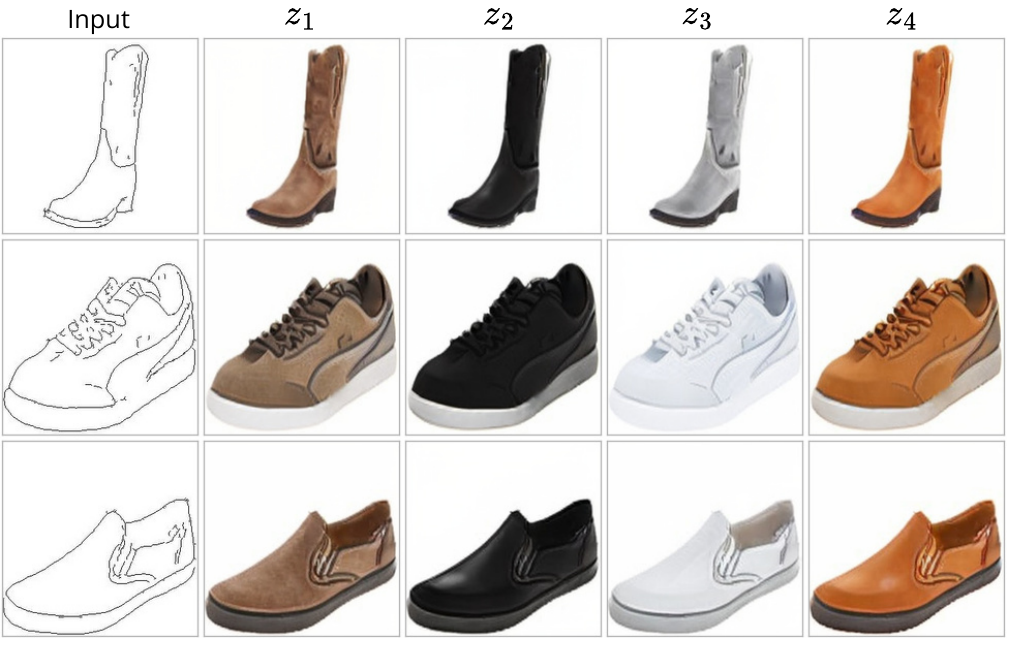}
  \caption{\textbf{Latent code consistency.} CycleDrift-Z controls appearance while preserving input semantics under fixed latent codes $z_i$.}
  \label{fig:latent_consistency}
\end{figure}

\smallskip \noindent \textbf{Multimodal Translation.} \cref{fig:latent_consistency} demonstrates the diversity and controllability afforded by the learned codebook in CycleDrift-Z on Edges $\to$ Shoes. Conditioning on a fixed latent code $z_i$ consistently transfers a distinct appearance across different input sketches while faithfully adhering to the underlying object shape. Moreover, although the codes are discrete, linearly interpolating between them produces smooth intermediate styles (\cref{sec:ablations}), enabling finer-grained appearance control. Results on additional translation tasks and further latent interpolations are in \cref{sec:supp_qualitative}.

\subsection{User Preference Study} \label{sec:user_study}
\begin{figure}[tb]
  \centering
  \includegraphics[width=\linewidth]{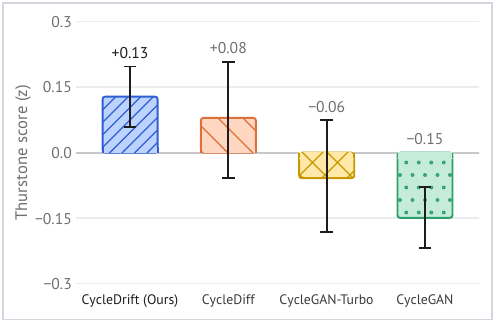}
  \caption{\textbf{User preference study.} Thurstone Case V z-scores computed from 1{,}620 pairwise choices by 15 participants over six translation tasks (higher is better). Error bars represent 95\% confidence intervals obtained by bootstrapping over observed users.}
  \label{fig:user_study}
\end{figure}

To evaluate perceptual quality, we conduct a two-alternative forced choice (2AFC) user study comparing \mbox{CycleDrift} against the baselines. Each trial shows a source image between two outputs; observers select the translation more realistic in the target domain and more faithful to the source pose and background. Comparing all six method pairs on three random test images per task yields 108 trials per participant, presented in randomized order and placement without method names. Fifteen observers working in image generation participated in the study. We analyze the results with the Thurstone Case V law of comparative judgment~\cite{thurstone1927law}, which provides a z-score for each method, and compute 95\% confidence intervals by bootstrapping over observers. As shown in \cref{fig:user_study}, CycleDrift achieves the highest preference score over all competing methods, surpassing CycleGAN and CycleGAN-Turbo by a wide margin. The overlapping confidence intervals indicate human preference is statistically indistinguishable from CycleDiff, aligning with our realism results in \cref{sec:quantitative}, and it is $296\times$ faster.

\subsection{Ablations} \label{sec:ablations}

\begin{figure*}[!t]
  \centering
  \begin{subfigure}[t]{0.429\textwidth}
    \includegraphics[width=\linewidth]{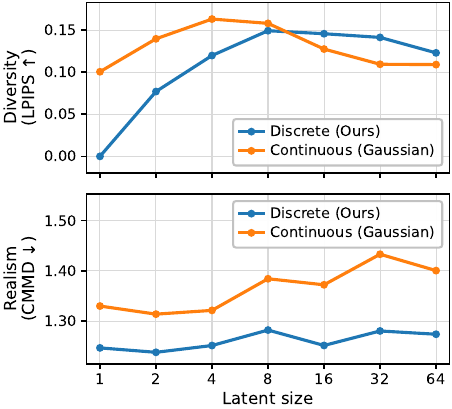}
    \caption{Diversity and realism vs.\ latent size on Male $\to$ Female.}
    \label{fig:latent_ablation}
  \end{subfigure}\hfill
  \begin{subfigure}[t]{0.549\textwidth}
    \includegraphics[width=\linewidth]{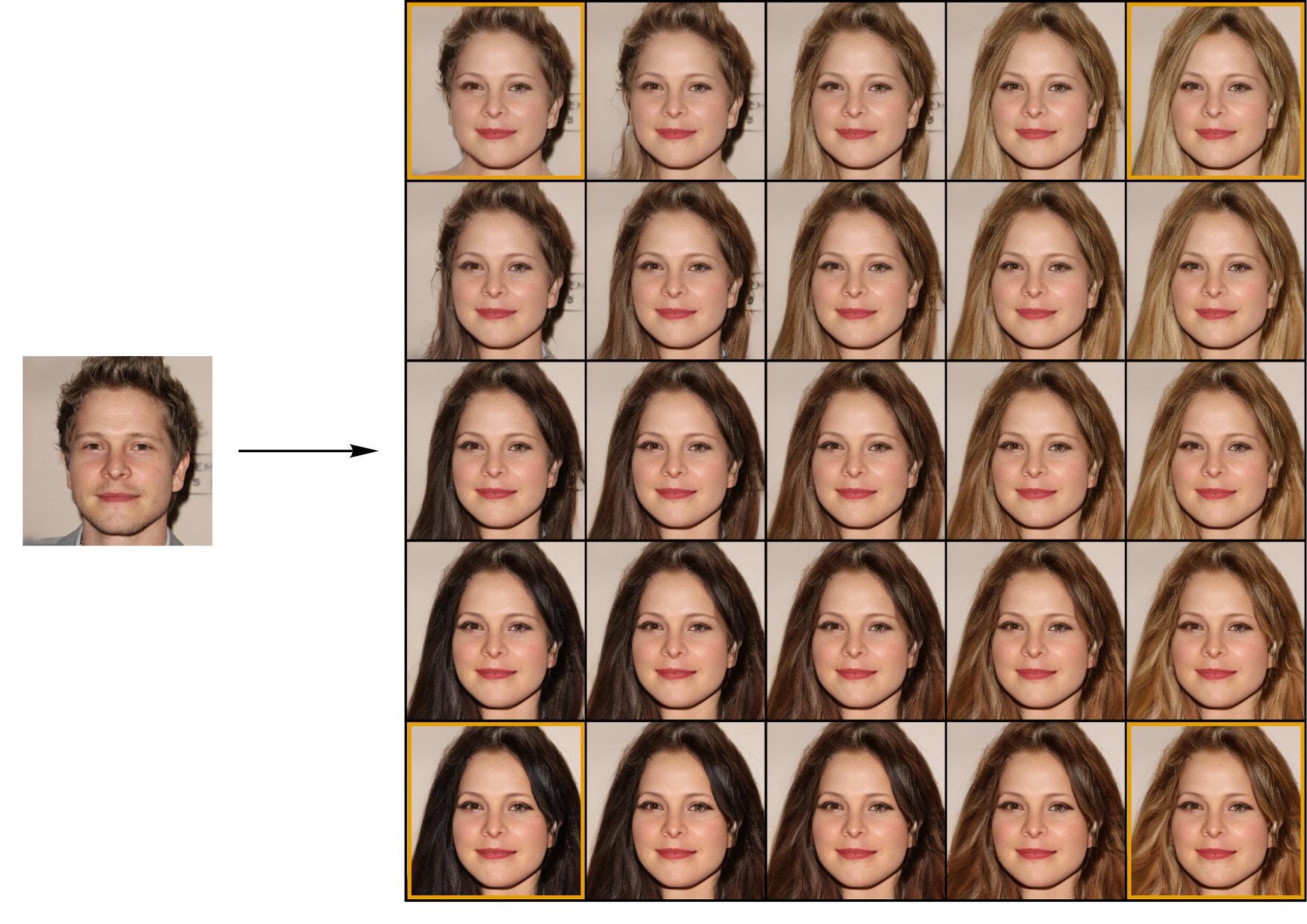}
    \caption{Latent interpolation: framed images use one-hot codes, the rest mix them.}
    \label{fig:interpolation}
  \end{subfigure}
  \caption{\textbf{Discrete vs.\ continuous latents.} Discrete latents yield more realistic translations than continuous ones across sizes (codes or Gaussian dims) and, with enough capacity, comparably diverse (a). Though trained on one-hot codes, they can still be interpolated (b).}
  \label{fig:latent_continuous}
\end{figure*}

\noindent \textbf{Gaussian Input Noise.} We train both CycleDrift and CycleDrift-Z with Gaussian noise concatenated channel-wise to the source images (\cref{sec:cycledrift}). As shown in \cref{tab:ablation_noise} (Male $\rightarrow$ Female), adding noise leaves metrics virtually unchanged: CycleDrift remains deterministic ($\text{LPIPS}\approx 0$), while CycleDrift-Z's diversity increases marginally. Thus, Gaussian input noise provides no meaningful benefit.

\begin{table}[tb]
    \centering
    \footnotesize
    \caption{\textbf{Effect of Gaussian input noise.} Injecting it yields similar metrics, with negligible improvement in output diversity.}
    \label{tab:ablation_noise}
    \setlength{\tabcolsep}{3pt}
    \renewcommand{\arraystretch}{1.2}
    \begin{tabular}{lccccc}
    \hline
    Model & Noise & FID $\downarrow$ & CMMD $\downarrow$ & SSIM $\uparrow$ & LPIPS $\uparrow$ \\
    \hline
    \multirow{2}{*}{CycleDrift} & \texttimes & 24.90 & 1.22 & 0.65 & 0 \\
     & \checkmark & 24.57 & 1.27 & 0.65 & $7{\times}10^{-4}$ \\
    \hline
    \multirow{2}{*}{CycleDrift-Z} & \texttimes & 24.62 & 1.28 & 0.65 & 0.13 \\
     & \checkmark & 24.58 & 1.29 & 0.66 & 0.14 \\
    \hline
    \end{tabular}
\end{table}

\medskip \noindent \textbf{Discrete vs.\ Continuous Latents.}
\cref{fig:latent_ablation} compares our discrete codebook against a continuous Gaussian latent of equal size $C$ on Male $\rightarrow$ Female (details in \cref{sec:supp_abl}). Relaxing the Gaussian prior yields consistently superior realism across all capacities, and comparable diversity for $C\ge8$. Furthermore, while continuous Gaussians theoretically offer smooth traversal over a discrete prior, mixing one-hot codes gradually interpolates hair color and style (\cref{fig:interpolation}).

\smallskip \noindent \textbf{Feature Extractor.}
To assess representation quality and potential evaluation bias, \cref{tab:ablation_extractor} compares three self-supervised extractors on Male $\to$ Female: the latent-space MAE-256 and MAE-640 from~\cite{deng2026drifting} (MAE-256 has smaller capacity and lacks ImageNet classification fine-tuning), and pixel-space DINOv2-B~\cite{dinov2} applied to decoded images (also without ImageNet fine-tuning). Stronger features substantially improve translation realism: MAE-640 outperforms MAE-256 across all metrics, while DINOv2-B keeps FID and KID stable and further lowers FD-DINOv2 and CMMD. This suggests that performance is primarily driven by representation strength rather than metric bias. However, requiring SD-VAE decoding makes DINOv2-B $1.8\times$ slower (\cref{sec:supp_quantitative}), so we adopt MAE-640 as our default.

\smallskip \noindent \textbf{Cycle Consistency.} On \mbox{SAR $\to$ RGB} and \mbox{Edges $\to$ Shoes}, we test the effect of $\mathcal{L}_{\text{cyc}}$ on faithfulness to ground-truth targets. Across both tasks, $\mathcal{L}_{\text{cyc}}$ improves target PSNR (\mbox{$17.56 \to 19.11$} and \mbox{$14.45 \to 14.79$\,dB}) and SSIM (\mbox{$0.436 \to 0.477$} and \mbox{$0.685 \to 0.697$}), while FID increases (\mbox{$56.65 \to 60.25$} and \mbox{$47.64 \to 47.84$}), consistent with the trade-off in \cref{fig:cycle_tradeoff}. This demonstrates \mbox{CycleDrift} extends to cross-modal tasks. We provide further results in \cref{sec:supp_abl}.

\begin{table}[tb]
    \centering
    \footnotesize
    \caption{\textbf{Effect of the feature extractor.} CycleDrift supports different extractors, and visual realism improves with their quality.}
    \label{tab:ablation_extractor}
    \setlength{\tabcolsep}{3pt}
    \renewcommand{\arraystretch}{1.2}
    \begin{tabular}{lcccc}
    \hline
    Feature Extractor & FID $\downarrow$ & KID $\downarrow$ & FD-DINOv2 $\downarrow$ & CMMD $\downarrow$ \\
    \hline
    MAE-256 & 27.41 & 0.457 & 423.6 & 1.600 \\
    MAE-640 (Default) & 24.90 & 0.256 & 318.6 & 1.222 \\
    DINOv2-B & 24.84 & 0.220 & 309.1 & 1.150 \\
    \hline
    \end{tabular}
\end{table}
\section{Conclusions}
\label{sec:conclusions}
We introduced CycleDrift, the first general-purpose application of drifting to unpaired image translation.
CycleDrift translates images in a single, non-adversarial step, matching the state-of-the-art diffusion quality in both metrics and human evaluations while running $296\times$ faster, enabling real-time applications such as streaming video translation.
Unlike recent one-step translators, it trains from scratch, without pretrained generators. 
Additionally, \mbox{CycleDrift-Z} enables multimodal translation by conditioning on discrete latent codes, which are simpler than continuous Gaussian latents and still support smooth interpolation.
Together, these results establish our method as a strong alternative to both adversarial and diffusion-based image translation models.

\smallskip \noindent \textbf{Limitations and Societal Impact.} Our approach depends on a frozen pretrained feature extractor and faces a faithfulness--realism trade-off from cycle consistency. Future work should scale to higher resolutions and larger datasets, where drifting's distribution estimation excels, or extend drifting to dual-bridge image translation via a shared latent space without explicit cycle losses. Finally, given the misuse risks of fast photorealistic synthesis, particularly on human faces, we discuss ethical considerations in \cref{sec:supp_ethics}.

\section*{Acknowledgements}

The project that gave rise to these results received the support of a fellowship from the ”la Caixa” Foundation (ID 100010434). The fellowship code is LCF/BQ/DFR26/12001105. We acknowledge Grant PID2025-175937NB-I00 and Grant AIA2025-163919-C52  funded by MICIU/AEI/ 10.13039/501100011033 and the European Union’s Horizon Europe research and innovation programme under grant agreement number 101214398 (ELLIOT). Furthermore, Serkan Sulun acknowledges funding from the Ramon Llull-AIRA Postdoctoral Programme (RLA-CVC-02), co-funded by the EU's Horizon Europe programme under Marie Skłodowska-Curie grant agreement number 101126667. 

{
    \small
    \bibliographystyle{ieeenat_fullname}
    \bibliography{main}
}

\clearpage

\renewcommand{\thesection}{S\arabic{section}}
\renewcommand{\thefigure}{S\arabic{figure}}
\renewcommand{\thetable}{S\arabic{table}}
\renewcommand{\theequation}{S\arabic{equation}}
\renewcommand{\thealgorithm}{S\arabic{algorithm}}
\renewcommand{\theHsection}{S\arabic{section}}
\renewcommand{\theHfigure}{S\arabic{figure}}
\renewcommand{\theHtable}{S\arabic{table}}
\renewcommand{\theHalgorithm}{S\arabic{algorithm}}

\maketitlesupplementary

\setcounter{section}{0}
\setcounter{figure}{0}
\setcounter{table}{0}
\setcounter{equation}{0}
\setcounter{algorithm}{0}
\setcounter{footnote}{0}

\noindent In this supplementary document, we expand our explanations and provide additional results for the main paper. \cref{sec:supp_impl} covers remaining implementation details, \cref{sec:supp_data} describes the datasets, \cref{sec:supp_results} presents more quantitative and qualitative results (with video comparisons in the supplementary archive), \cref{sec:supp_abl} clarifies and extends our ablation studies, and \cref{sec:supp_ethics} addresses ethical considerations.

\section{Implementation} \label{sec:supp_impl}

\subsection{Drifting Generator} \label{sec:supp_drifting}

\cref{tab:suppl_config} summarizes the configuration of our drifting generators, with further explanation of each component below.

\smallskip \noindent \textbf{Architecture.} Each generator is a DiT-B/2~\cite{peebles2023scalable}: hidden size 768, 12 blocks with 12 heads, patch size 2, plus 16 learnable register tokens~\cite{darcet2024vision}.
Its input is the $32{\times}32{\times}4$ SD-VAE~\cite{rombach2022high} latent of the source image, used in place of the noise of~\cite{deng2026drifting}, and its output is a latent of the same size. 
In CycleDrift-Z, codebook embeddings are learned 768-dimensional vectors that modulate every block through adaptive layer normalization (adaLN)~\cite{peebles2023scalable}.

\smallskip \noindent \textbf{Drifting Loss.}
We adopt the framework of Deng et al.~\cite{deng2026drifting} directly, approximating loss expectations via minibatch estimates. The only modification is that we omit their sample queue: rather than maintaining a memory bank across iterations, we draw positive samples directly from the training split. Specifically, we compute the drifting loss using $N_\text{pos} = 128$ newly sampled positives against $N_\text{gen} = 64$ generated negatives per domain, yielding an effective batch size of $B = 64$ per translation direction.

\begin{table}[b]
\centering
\caption{\textbf{Configuration of our drifting generators.}}
\label{tab:suppl_config}
\small
\setlength{\tabcolsep}{11pt}
\renewcommand{\arraystretch}{1.3}
\begin{tabular}{l|c}
\hline
\rowcolor{gray!15}
\multicolumn{2}{l}{\textbf{\textit{Architecture}}} \\
Model & DiT-B/2 \\
Input size & $32 \times 32 \times 4$ \\
Patch size & $2 \times 2$ \\
Hidden dimension & 768 \\
Transformer depth (blocks) & 12 \\
Register tokens & 16 \\
\hline
\rowcolor{gray!15}
\multicolumn{2}{l}{\textbf{\textit{Drifting Loss}}} \\
Positive samples ($N_\text{pos}$) & 128 (per domain) \\
Generated samples ($N_\text{gen}$) & 64 (per domain) \\
Effective batch size ($B$) & 64 (per domain) \\
Temperatures ($\tau$) & $\{0.02, 0.05, 0.2\}$ \\
\hline
\end{tabular}
\end{table}

\subsection{CycleDrift-Z} \label{sec:suppl_cycledriftz}

CycleDrift incorporates cycle consistency into the setup introduced in \cref{sec:supp_drifting}. \cref{alg:cycledrift} outlines the training procedure for our methods, and we provide further clarification on how CycleDrift is extended to CycleDrift-Z below.

\begin{algorithm}[t]
\definecolor{codeblue}{rgb}{0.25,0.5,0.5}
\definecolor{codekw}{rgb}{0.85,0.18,0.50}
\definecolor{codeviol}{HTML}{8D5DD6}%
\lstset{
  language=python,
  moredelim=[is][\color{codeviol}]{@}{@},
  backgroundcolor=\color{white},
  basicstyle=\fontsize{7.5pt}{7.5pt}\ttfamily\selectfont,
  columns=fullflexible,
  breaklines=true,
  captionpos=b,
  commentstyle=\fontsize{7.5pt}{7.5pt}\color{codeblue},
  keywordstyle=\fontsize{7.5pt}{7.5pt}\color{codekw},
}
\caption[CycleDrift Training]{Training of CycleDrift and CycleDrift-Z.

\vspace{0.1cm}
\footnotesize Note: \textcolor{codeviol}{Purple} code is only for CycleDrift-Z (${X\to Y\to X}$ shown).
}
\label{alg:cycledrift}
\begin{lstlisting}
# x: [N_gen, 4, 32, 32], a minibatch from p_X
# y_pos: [N_pos, 4, 32, 32], target samples from p_Y
# F_XY, F_YX: generators X->Y, Y->X
# phi: frozen feature extractor (multi-scale)
# compute_V: drifting field, as in Deng et al.
@# E_X, E_Y: recovery encoders, logits over C codes@   
# lam_cyc: cycle-consistency weight
@# lam_lat: code-recovery weight@  

@z_y = randint(C, [N_gen]) # z_y from p_Z@

y_hat = F_XY(x@, z_y@) # translate X to Y                   
f, f_pos = phi(y_hat), phi(y_pos) # features
f_neg = f # use generated samples also as negatives
V = compute_V(f, f_pos, f_neg)
L_drift = mse_loss(f, stopgrad(f + V))

@l_y_hat = E_Y(x, y_hat) # logits for the code of y@                    
@L_lat = cross_entropy(l_y_hat, z_y)@                       
@l_x_hat = E_X(x, y_hat) # logits for the code of x@
@z_x_hat = gumbel_softmax(l_x_hat, hard=True)@

x_hat = F_YX(y_hat@, z_x_hat@) # translate back to X    
L_cyc = L1_loss(x_hat, x)

loss = L_drift + lam_cyc * L_cyc @+ lam_lat * L_lat@
\end{lstlisting}
\end{algorithm}

\smallskip \noindent \textbf{One Code Token.}
To enable multimodal translation, \mbox{CycleDrift-Z} requires a recoverable latent code the generator cannot ignore (\cref{sec:cycledrift_z}). In contrast, Deng~\etal~\cite{deng2026drifting} use a codebook solely for extra stochastic variation, summing $S=32$ style tokens sampled from $C=64$ learnable embeddings without needing to recover them. In \mbox{CycleDrift-Z}, recovering the latents for $S > 1$ would require disentangling each selected embedding from the other $S-1$. Setting $S = 1$ avoids this ambiguity, reducing recovery to $C$-way classification and ensuring training codes are always valid codebook entries, while continuous style variation remains available at inference via interpolation (\cref{sec:supp_qualitative}).

\smallskip \noindent \textbf{Recovery Encoders.}
Adapted from~\cite{almahairi2018augmented}, the recovery encoders $E_X$ and $E_Y$ are lightweight convolutional networks with 100k parameters each, used only during training. Each encoder takes an $8$-channel tensor ($32 \times 32 \times 8$) formed by concatenating the input and the generated SD-VAE latents. It processes this tensor through three strided convolutional layers with ReLU activations, global average pooling, and a linear head that outputs $C$ logits to predict the codebook index, thereby framing latent recovery as a classification task.

\subsection{Baselines} \label{sec:suppl_baselines}

We train all baselines following the official implementations and evaluate them on the test sets (\cref{sec:supp_data}) at $256{\times}256$:

\begin{itemize}
    \item \mbox{CycleGAN}~\cite{zhu2017unpaired}: Standard training configuration with the default ResNet-9~\cite{he2016deep} generator.
    \item \mbox{CycleGAN-Turbo}~\cite{cycleganturbo}: Unpaired image translation script, with a fixed target-domain prompt (e.g., \textit{picture of a cat}). It uses SD-Turbo~\cite{sauer2024adversarial} with LoRA~\cite{hu2022lora} adapters.
    \item \mbox{CycleDiff}~\cite{cyclediff}: Dataset-specific configurations, training two variational autoencoders (VAEs)~\cite{kingma2014auto} and latent diffusion models (LDMs)~\cite{rombach2022high} before the cycle translator.
\end{itemize}

\section{Datasets} \label{sec:supp_data}

All images are resized to $256{\times}256$, with split sizes summarized in \cref{tab:supp_splits}. We use AFHQv2~\cite{karras2021starganv3} instead of AFHQ~\cite{choi2020starganv2}, though we refer to it simply as AFHQ. For CelebA-HQ~\cite{karras2018progressive}, we adopt StarGAN v2's~\cite{choi2020starganv2} split of 28,000 training and 2,000 validation images, using the latter as our test set. After removing 5 male and 19 female duplicate training pairs that are byte-identical under different filenames (none in validation), we retain 10,052 male and 17,924 female training images. Edges2Shoes~\cite{isola2017image} and WHU-OPT-SAR~\cite{li2022mcanet} follow their official splits, using $256{\times}256$ patches for WHU-OPT-SAR. Although both datasets are paired, pairings are used solely during evaluation to compare translations against ground truths (\cref{sec:supp_abl}).

\begin{table}[tb]
\centering
\caption{\textbf{Dataset split statistics.} Number of images in the training and test sets for each translation task ($X \leftrightarrow Y$).}
\label{tab:supp_splits}
\small
\setlength{\tabcolsep}{4.5pt}
\renewcommand{\arraystretch}{1.2}
\begin{tabular}{lrrrr}
\hline
\textbf{Task} & \textbf{Train $X$} & \textbf{Train $Y$} & \textbf{Test $X$} & \textbf{Test $Y$} \\
\hline
Cat $\leftrightarrow$ Dog~\cite{choi2020starganv2, karras2021starganv3}           &  5,065 &  4,678 &   493 &   491 \\
Dog $\leftrightarrow$ Wild~\cite{choi2020starganv2, karras2021starganv3}          &  4,678 &  4,593 &   491 &   483 \\
Male $\leftrightarrow$ Female~\cite{karras2018progressive}  & 10,052 & 17,924 & 1,000 & 1,000 \\
Edges $\leftrightarrow$ Shoes~\cite{isola2017image} & 49,825 & 49,825 &   200 &   200 \\
SAR $\leftrightarrow$ RGB~\cite{li2022mcanet} & 5,600 & 5,600 & 1,400 & 1,400 \\
\hline
\end{tabular}
\end{table}

\section{Additional Results} \label{sec:supp_results}

\subsection{Quantitative Results} \label{sec:supp_quantitative}

\noindent \textbf{Realism.}
\cref{tab:supp_realism} extends \cref{tab:sota} with Fr\'echet Distance in DINOv2~\cite{dinov2} feature space (\mbox{FD-DINOv2})~\cite{stein2023exposing} plus precision, recall~\cite{kynkaanniemi2019improved}, density, and coverage~\cite{naeem2020reliable} computed on the same features using $k=5$ nearest neighbors against the target test set. We also include real-data values comparing target training and test distributions, which serve as a reference and are excluded from rankings. DINOv2 features are independent of the latent MAE-640~\cite{he2022masked} feature extractor (as noted in \cref{sec:experiment_setup}). Moreover, generation quality is disentangled: precision and density quantify sample fidelity, whereas recall and coverage reflect distribution diversity.

\mbox{CycleDrift} outperforms CycleDiff on FD-DINOv2 in four of six translation directions (Cat $\to$ Dog, Dog $\to$ Wild, and Male $\leftrightarrow$ Female), and \mbox{CycleDrift-Z} in five (additionally Wild $\to$ Dog).
On CelebA-HQ, \mbox{CycleDrift} achieves the highest recall, density, and coverage in both directions, and the highest precision on Male $\to$ Female (tied with \mbox{CycleDrift-Z}), whereas \mbox{CycleDrift-Z} leads across all four metrics on Cat $\to$ Dog.
Conversely, CycleDiff performs best on Dog $\to$ Cat (FD-DINOv2 $623.8$ vs.\ $920.6$ for \mbox{CycleDrift} and $902.9$ for \mbox{CycleDrift-Z}) and achieves the best precision ($0.69$) and density ($0.40$) on Wild $\to$ Dog.

\begin{table*}[t]
\centering
\footnotesize
\caption{\textbf{Realism comparison across translation tasks.} Best results in \textbf{bold}, second best \underline{underlined}. We report FID, KID ($\times 100$), FD-DINOv2 (FD-DINO), and CMMD, alongside $k$-nearest-neighbor ($k=5$) precision ($P$), recall ($R$), density ($D$), and coverage ($C$) computed in DINOv2 feature space. \emph{Real data} evaluates real target training images against the target test set as a reference (not ranked).}
\label{tab:supp_realism}
\setlength{\tabcolsep}{2.3pt}
\renewcommand{\arraystretch}{1.15}
\setlength{\aboverulesep}{0pt}\setlength{\belowrulesep}{0pt}
\setlength{\cmidrulekern}{1.5pt}
\begin{tabular}{@{}l *{16}{c}@{}}
\toprule
Model & FID $\downarrow$ & KID $\downarrow$ & FD-DINO $\downarrow$ & CMMD $\downarrow$ & P $\uparrow$ & R $\uparrow$ & D $\uparrow$ & C $\uparrow$ & FID $\downarrow$ & KID $\downarrow$ & FD-DINO $\downarrow$ & CMMD $\downarrow$ & P $\uparrow$ & R $\uparrow$ & D $\uparrow$ & C $\uparrow$ \\
\midrule
& \multicolumn{8}{c}{Cat $\rightarrow$ Dog} & \multicolumn{8}{c}{Dog $\rightarrow$ Cat} \\
\cmidrule(lr){2-9} \cmidrule(lr){10-17}
CycleGAN~\cite{zhu2017unpaired} & 79.19 & 3.859 & 1750.0 & 2.828 & 0.18 & 0.17 & 0.06 & 0.11 & 30.04 & 0.554 & 1097.0 & 2.033 & 0.19 & 0.81 & 0.05 & 0.11 \\
CycleGAN-Turbo~\cite{cycleganturbo} & 122.74 & 8.067 & 2379.0 & 2.516 & 0.02 & 0.00 & 0.01 & 0.02 & 107.98 & 6.856 & 2454.7 & 1.564 & 0.04 & 0.11 & 0.01 & 0.01 \\
CycleDiff~\cite{cyclediff} & 52.78 & 1.470 & 1187.2 & 0.484 & \underline{0.65} & 0.64 & \underline{0.32} & 0.47 & 26.46 & 0.362 & \textbf{623.8} & \textbf{0.384} & \textbf{0.47} & \textbf{0.87} & \textbf{0.19} & \textbf{0.37} \\
\rowcolor{gray!10}CycleDrift (Ours) & \underline{43.46} & \underline{0.776} & \underline{1131.7} & \underline{0.397} & 0.60 & \underline{0.72} & 0.30 & \underline{0.49} & \underline{26.24} & \underline{0.328} & 920.6 & 0.494 & 0.23 & \underline{0.82} & \underline{0.07} & 0.15 \\
\rowcolor{gray!10}CycleDrift-Z (Ours) & \textbf{39.87} & \textbf{0.462} & \textbf{1061.1} & \textbf{0.334} & \textbf{0.66} & \textbf{0.80} & \textbf{0.35} & \textbf{0.55} & \textbf{25.78} & \textbf{0.311} & \underline{902.9} & \underline{0.480} & \underline{0.24} & \underline{0.82} & \underline{0.07} & \underline{0.16} \\
\textit{Real data} & \textit{31.33} & \textit{$-$0.006} & \textit{555.4} & \textit{0.009} & \textit{0.97} & \textit{0.97} & \textit{0.98} & \textit{0.97} & \textit{20.16} & \textit{$-$0.010} & \textit{232.6} & \textit{0.006} & \textit{0.91} & \textit{0.93} & \textit{0.96} & \textit{0.97} \\
\midrule[\heavyrulewidth]
& \multicolumn{8}{c}{Wild $\rightarrow$ Dog} & \multicolumn{8}{c}{Dog $\rightarrow$ Wild} \\
\cmidrule(lr){2-9} \cmidrule(lr){10-17}
CycleGAN~\cite{zhu2017unpaired} & 79.38 & 3.443 & 1962.0 & 2.237 & 0.19 & 0.08 & 0.05 & 0.09 & 33.93 & 1.067 & 946.2 & 1.654 & 0.08 & \textbf{0.72} & 0.02 & 0.04 \\
CycleGAN-Turbo~\cite{cycleganturbo} & 98.86 & 3.309 & 2781.1 & 1.842 & 0.11 & 0.00 & 0.02 & 0.01 & 63.73 & 2.735 & 2368.3 & 1.283 & 0.00 & 0.29 & 0.00 & 0.00 \\
CycleDiff~\cite{cyclediff} & 51.07 & 1.261 & \underline{1225.9} & \underline{0.451} & \textbf{0.69} & 0.58 & \textbf{0.40} & \underline{0.51} & 33.29 & 0.997 & 673.5 & \textbf{0.486} & \underline{0.23} & 0.62 & \textbf{0.11} & \textbf{0.23} \\
\rowcolor{gray!10}CycleDrift (Ours) & \underline{44.75} & \underline{0.798} & 1230.2 & 0.453 & 0.57 & \underline{0.68} & 0.26 & 0.43 & \underline{18.53} & \underline{0.229} & \underline{610.4} & 0.669 & 0.20 & \underline{0.63} & 0.07 & \underline{0.07} \\
\rowcolor{gray!10}CycleDrift-Z (Ours) & \textbf{39.01} & \textbf{0.350} & \textbf{1131.8} & \textbf{0.383} & \underline{0.62} & \textbf{0.72} & \underline{0.33} & \textbf{0.52} & \textbf{17.73} & \textbf{0.228} & \textbf{577.0} & \underline{0.667} & \textbf{0.25} & 0.62 & \underline{0.08} & \underline{0.07} \\
\textit{Real data} & \textit{31.51} & \textit{$-$0.004} & \textit{559.5} & \textit{0.009} & \textit{0.96} & \textit{0.98} & \textit{0.98} & \textit{0.97} & \textit{9.02} & \textit{$-$0.012} & \textit{144.4} & \textit{0.006} & \textit{0.85} & \textit{0.89} & \textit{0.94} & \textit{0.96} \\
\midrule[\heavyrulewidth]
& \multicolumn{8}{c}{Male $\rightarrow$ Female} & \multicolumn{8}{c}{Female $\rightarrow$ Male} \\
\cmidrule(lr){2-9} \cmidrule(lr){10-17}
CycleGAN~\cite{zhu2017unpaired} & 40.69 & 1.780 & 723.2 & 2.858 & 0.51 & 0.26 & 0.21 & 0.25 & 54.76 & 2.928 & 792.5 & 2.834 & 0.82 & 0.25 & 0.62 & 0.28 \\
CycleGAN-Turbo~\cite{cycleganturbo} & 42.65 & 2.410 & 847.8 & 2.819 & 0.46 & 0.24 & 0.16 & 0.16 & 59.67 & 3.680 & 866.8 & 2.743 & 0.76 & 0.10 & 0.54 & 0.28 \\
CycleDiff~\cite{cyclediff} & 34.68 & 1.303 & 440.3 & \underline{1.274} & \underline{0.70} & 0.57 & 0.48 & 0.54 & 36.47 & 1.157 & 538.9 & 1.686 & \textbf{0.85} & \underline{0.46} & 0.74 & 0.60 \\
\rowcolor{gray!10}CycleDrift (Ours) & \underline{24.90} & \underline{0.256} & \textbf{318.6} & \textbf{1.222} & \textbf{0.76} & \textbf{0.67} & \textbf{0.69} & \textbf{0.78} & \underline{27.70} & \textbf{0.315} & \textbf{453.7} & \textbf{1.558} & 0.82 & \textbf{0.50} & \textbf{0.81} & \textbf{0.71} \\
\rowcolor{gray!10}CycleDrift-Z (Ours) & \textbf{24.62} & \textbf{0.237} & \underline{321.1} & 1.278 & \textbf{0.76} & \underline{0.65} & \underline{0.67} & \underline{0.76} & \textbf{27.61} & \underline{0.319} & \underline{458.2} & \underline{1.606} & \underline{0.83} & \textbf{0.50} & \underline{0.77} & \underline{0.68} \\
\textit{Real data} & \textit{22.54} & \textit{0.098} & \textit{187.3} & \textit{0.030} & \textit{0.84} & \textit{0.89} & \textit{0.81} & \textit{0.92} & \textit{24.44} & \textit{0.059} & \textit{240.4} & \textit{0.021} & \textit{0.88} & \textit{0.92} & \textit{0.90} & \textit{0.95} \\
\bottomrule
\end{tabular}%
\end{table*}

\smallskip \noindent \textbf{Faithfulness.}
\cref{tab:supp_domain} evaluates AFHQ translations quantitatively by measuring how often translated test images are classified into the intended target domain. Specifically, we apply a zero-shot CLIP~\cite{radford2021learning} classifier and an ImageNet-pretrained ConvNeXt~\cite{liu2022convnet,russakovsky2015imagenet} classifier over the 1,000 ImageNet classes, counting a sample as in-domain when its top-1 prediction falls within the target domain's classes.

\begin{table*}[t]
\centering
\small
\caption{\textbf{Target-domain classification rate on AFHQ.} Percentage (\%) of generated images assigned to the target domain by a zero-shot CLIP classifier and an ImageNet-pretrained ConvNeXt classifier (higher is better). \mbox{CycleDrift-Z} scores are averaged over 10 latent draws. Best results in \textbf{bold}, second best \underline{underlined}. \emph{Real data} provides a reference obtained from real test images (not ranked). Both classifiers predict over the 1,000 ImageNet classes (with CLIP we use the prompt \textit{a photo of a \{class\}}); an image counts as in-domain when its top-1 class belongs to the target domain (\textit{Cat}: 5 domestic-cat classes; \textit{Dog}: 118 dog classes; \textit{Wild}: wolves, coyote, foxes, big cats).}
\label{tab:supp_domain}
\setlength{\tabcolsep}{2.5pt}
\renewcommand{\arraystretch}{1.15}
\setlength{\aboverulesep}{0pt}\setlength{\belowrulesep}{0pt}
\setlength{\cmidrulekern}{1.5pt}
\begin{tabular}{@{}l *{8}{c}@{}}
\toprule
 & \multicolumn{2}{c}{Cat $\rightarrow$ Dog} & \multicolumn{2}{c}{Dog $\rightarrow$ Cat} & \multicolumn{2}{c}{Wild $\rightarrow$ Dog} & \multicolumn{2}{c}{Dog $\rightarrow$ Wild} \\
\cmidrule(lr){2-3} \cmidrule(lr){4-5} \cmidrule(lr){6-7} \cmidrule(lr){8-9}
Model & CLIP $\uparrow$ & ConvNeXt $\uparrow$ & CLIP $\uparrow$ & ConvNeXt $\uparrow$ & CLIP $\uparrow$ & ConvNeXt $\uparrow$ & CLIP $\uparrow$ & ConvNeXt $\uparrow$ \\
\midrule
CycleGAN~\cite{zhu2017unpaired} & 81.3 & 83.0 & 84.7 & 91.6 & 65.4 & 67.7 & 76.6 & 91.9 \\
CycleGAN-Turbo~\cite{cycleganturbo} & 77.1 & 61.1 & 30.5 & 37.1 & 45.1 & 19.5 & 51.3 & 72.1 \\
CycleDiff~\cite{cyclediff} & 95.3 & 94.3 & \textbf{89.0} & \underline{92.1} & \textbf{93.8} & \textbf{91.5} & 72.1 & 94.3 \\
\rowcolor{gray!10}\mbox{CycleDrift} (Ours) & \underline{96.8} & \underline{95.9} & \underline{85.1} & \textbf{92.9} & 90.7 & 88.6 & \underline{85.5} & \textbf{96.9} \\
\rowcolor{gray!10}\mbox{CycleDrift-Z} (Ours) & \textbf{97.2} & \textbf{96.2} & 84.7 & 91.8 & \underline{91.9} & \underline{90.5} & \textbf{88.1} & \underline{96.4} \\
\emph{Real data} & \emph{97.4} & \emph{95.5} & \emph{89.0} & \emph{94.7} & \emph{97.4} & \emph{95.5} & \emph{90.7} & \emph{100.0} \\
\bottomrule
\end{tabular}%
\end{table*}

Under CLIP, translations for CycleDrift (85.1--96.8\%) and CycleDrift-Z (84.7--97.2\%) are close to CycleDiff (72.1--95.3\%), exceeding it in two of four directions and approaching real target images (89.0--97.4\%). CycleGAN and CycleGAN-Turbo, in contrast, reach only 65.4--84.7\% and 30.5--77.1\%. The lower target-domain rates agree with the incomplete translations of the GAN baselines (\cref{sec:qualitative}).

\begin{table*}[tb]
\centering
\small
\caption{\textbf{Training cost across drifting feature extractors.} \emph{Params} reports the parameters for one generator (both updated during training), excluding the frozen SD-VAE (83.7\,M). \emph{Latent} indicates whether the extractor uses SD-VAE latents ($\checkmark$) or decoded images ($\times$).}
\label{tab:suppl_training_cost}
\setlength{\tabcolsep}{5pt}
\renewcommand{\arraystretch}{1.3}
\providecommand{\checkmark}{$\checkmark$}
\begin{tabular}{l c l c c c c}
\hline
Model & Params (M) & Feature Extractor & Latent & Extractor Params (M) & Training Time (h) & Peak GPU Memory (GB) \\
\hline
\multirow{3}{*}{CycleDrift} & \multirow{3}{*}{85.1} & MAE-256 & $\checkmark$ & 340.8 & 15.2 & 20.3 \\
 & & MAE-640 (Default) & $\checkmark$ & 2,129.7 & 26.1 & 40.7 \\
 & & DINOv2-B & $\times$ & 86.6 & 47.7 & 26.9 \\ 
\hline
\multirow{3}{*}{CycleDrift-Z} & \multirow{3}{*}{128.9} & MAE-256 & $\checkmark$ & 340.8 & 16.4 & 22.5 \\
 & & MAE-640 (Default) & $\checkmark$ & 2,129.7 & 27.4 & 43.0 \\
 & & DINOv2-B & $\times$ & 86.6 & 49.3 & 29.1 \\ 
\hline
\end{tabular}
\end{table*}

\smallskip \noindent \textbf{Training Cost.}
\cref{tab:suppl_training_cost} reports the training cost for each drifting feature extractor over $30{,}000$ steps (total time scales linearly with single-step latency). Since the MAE extractors receive SD-VAE latents directly, training requires no VAE evaluations. By contrast, DINOv2-B operates in pixel space and must decode the generated latents at every step. Therefore, despite its larger parameter count, MAE-640 is roughly $1.8\times$ faster ($26.1$ vs.\ $47.7$\,hours for \mbox{CycleDrift}, and $27.4$ vs.\ $49.3$\,hours for \mbox{CycleDrift-Z}). This efficiency motivates our choice of MAE-640 as the default extractor.

\begin{figure*}[t]
    \centering
    \includegraphics[width=\linewidth]{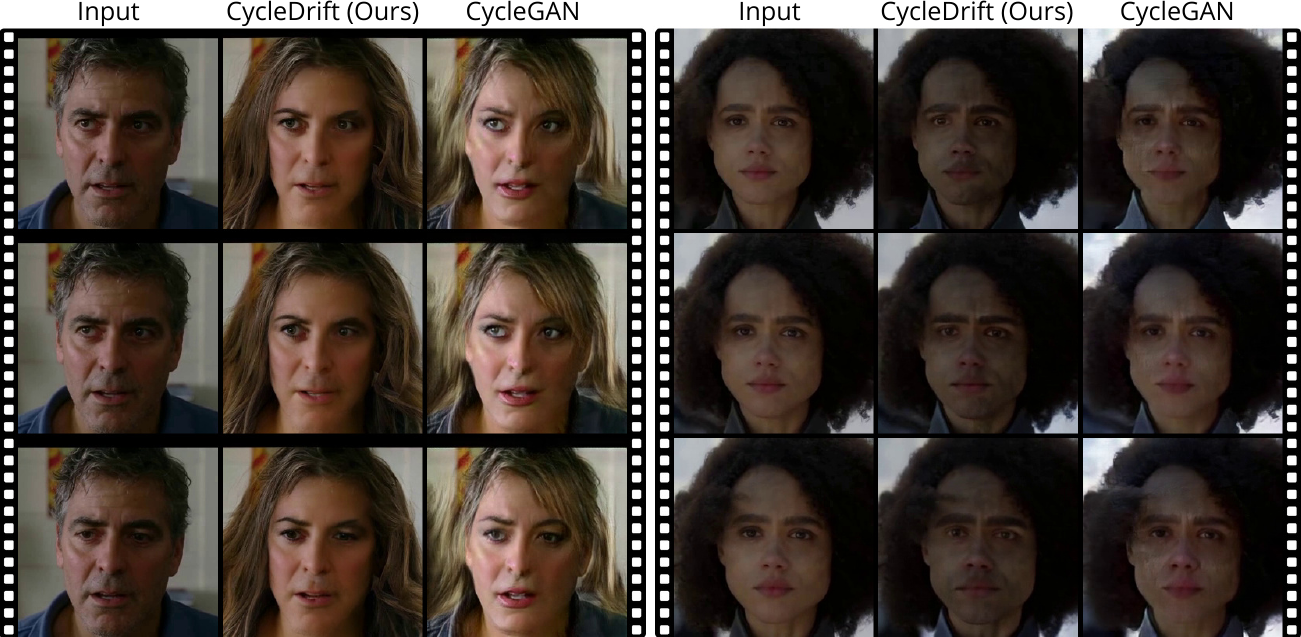}
    \caption{\textbf{Preview of the video results.} Three frames from a single clip per direction (left: Male $\rightarrow$ Female; right: Female $\rightarrow$ Male). Each frame is translated independently, and both models are trained on still images. Full videos are provided in the supplementary archive.}
    \label{fig:suppl_video_comparison}
\end{figure*}

\subsection{Qualitative Results} \label{sec:supp_qualitative}

\noindent \textbf{Video Translations.} The supplementary archive includes an offline webpage showing four 3-second video translations (24--25\,FPS) alongside their inputs. To assess generalization and real-time performance, we apply CycleDrift, trained on CelebA-HQ images, to $256{\times}256$ CelebV-HQ~\cite{zhu2022celebvhq} clips without fine-tuning or temporal regularization (frames are translated independently and faster than real time, \cref{sec:quantitative}). \cref{fig:suppl_video_comparison} shows representative frames from one video clip per direction. We compare exclusively against CycleGAN, the only baseline capable of real-time translation. We also highlight that per-frame processing can cause flickering, and the domain shift from CelebA-HQ portraits to in-the-wild videos can introduce artifacts. For instance, while Female $\rightarrow$ Male translations shift toward stronger masculine features than CycleGAN (e.g., wider jawline), they also exhibit darker textures.

\begin{figure*}[t]
    \centering
    \includegraphics[width=\linewidth]{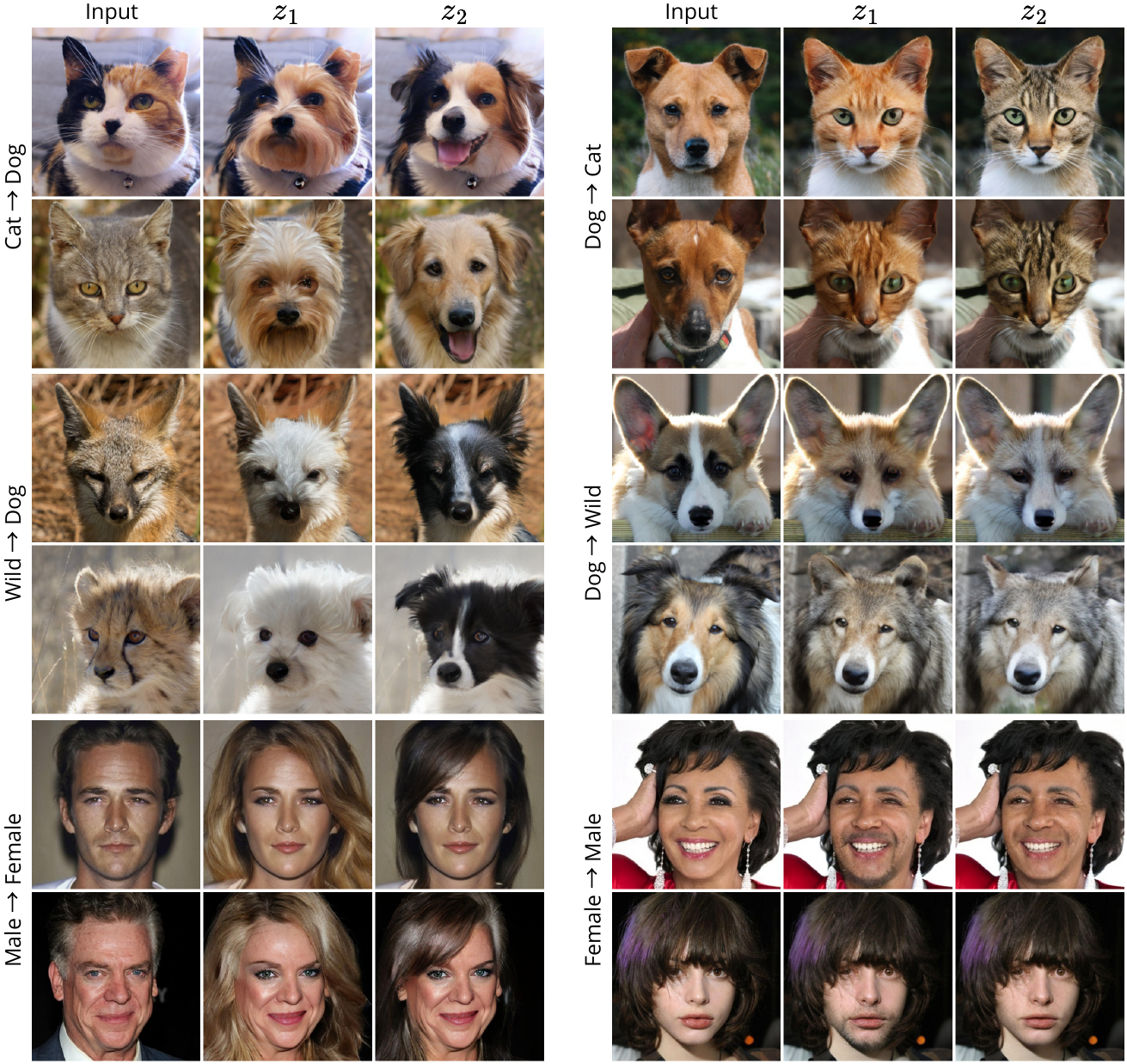}
    \caption{\textbf{Code consistency of CycleDrift-Z across the six translation tasks.} For each direction, two input images are translated using the same discrete codes $z_1$ and $z_2$. Each code produces a consistent appearance while preserving both input pose and spatial layout.}
    \label{fig:supp_consistency}
\end{figure*}

\noindent \textbf{Code Consistency.}
\cref{fig:supp_consistency} evaluates latent code consistency across all six benchmark directions (extending \cref{fig:latent_consistency}): fixing a code $z$ in \mbox{CycleDrift-Z} induces a shared target style across different inputs while preserving each source's pose and layout. For instance, switching between $z_1$ and $z_2$ yields nearly identical Female $\to$ Male translations, except one adds a beard while the other remains clean-shaven.

\begin{figure*}[t]
    \centering
    \includegraphics[width=\linewidth]{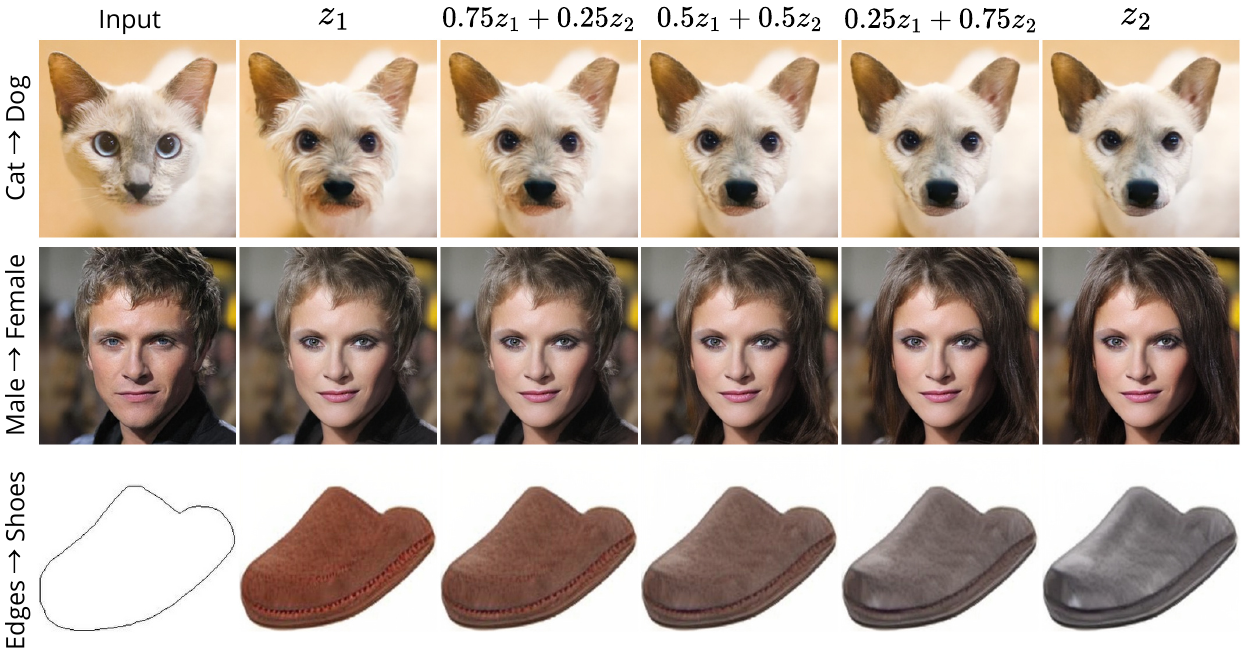}
    \caption{\textbf{Code interpolation with CycleDrift-Z.} Linear interpolation between two one-hot latent codes $z_1$ and $z_2$ across Cat $\to$ Dog, Male $\to$ Female, and Edges $\to$ Shoes tasks, producing smooth transitions in target appearance while faithfully preserving input structure.}
    \label{fig:supp_interpolation}
\end{figure*}

\smallskip \noindent \textbf{Code Interpolation.} Complementing the interpolation results in the main paper (\cref{fig:interpolation}), \cref{fig:supp_interpolation} shows additional code-mixing examples. Notably, although \mbox{CycleDrift-Z} is trained exclusively on discrete one-hot codes, convex interpolations produce smooth, gradual appearance transitions.

\subsection{Additional Comparisons} \label{sec:supp_additional_baselines}

\noindent \textbf{Setup.}
We further compare against UNSB~\cite{kim2024unsb}, an adversarially trained Schrödinger-bridge few-step model (5 by default), placing its number of function evaluations between \mbox{CycleDrift} (1) and \mbox{CycleDiff} (100); and StarGAN v2~\cite{choi2020starganv2}, a multimodal GAN~\cite{goodfellow2014generative} counterpart to \mbox{CycleDrift-Z}. Since we evaluate these models without retraining, we omit them from the main-paper analysis for fairness. An official UNSB checkpoint is available only for Male $\rightarrow$ Female, so we report UNSB for this direction alone, whereas StarGAN v2 provides checkpoints for both AFHQ and CelebA-HQ. We follow the same evaluation protocol as in \cref{sec:experiment_setup}.

\begin{table*}[t]
\centering
\small
\caption{\textbf{Additional quantitative comparison across translation tasks.} Best in \textbf{bold}, second best \underline{underlined}. Diversity is measured only for multimodal models (StarGAN v2 and CycleDrift-Z); ``--'' denotes inapplicable, or, for UNSB in Female $\to$ Male, unavailable.}
\label{tab:supp_baselines}
\setlength{\tabcolsep}{1.3pt}
\renewcommand{\arraystretch}{1.05}
\setlength{\aboverulesep}{0pt}\setlength{\belowrulesep}{0pt}
\setlength{\cmidrulekern}{1.5pt}
\begin{tabular}{@{}l *{12}{w{c}{32.5pt}}@{}}
\toprule
 & \multicolumn{3}{c}{Realism} & \multicolumn{2}{c}{Faithfulness} & \multicolumn{1}{c}{Diversity} & \multicolumn{3}{c}{Realism} & \multicolumn{2}{c}{Faithfulness} & \multicolumn{1}{c}{Diversity} \\
\cmidrule(lr){2-4} \cmidrule(lr){5-6} \cmidrule(lr){7-7} \cmidrule(lr){8-10} \cmidrule(lr){11-12} \cmidrule(lr){13-13}
Model & FID $\downarrow$ & KID $\downarrow$ & CMMD $\downarrow$ & SSIM $\uparrow$ & DINO-S $\downarrow$ & LPIPS $\uparrow$ & FID $\downarrow$ & KID $\downarrow$ & CMMD $\downarrow$ & SSIM $\uparrow$ & DINO-S $\downarrow$ & LPIPS $\uparrow$ \\
\midrule
 & \multicolumn{6}{c}{Cat $\rightarrow$ Dog} & \multicolumn{6}{c}{Dog $\rightarrow$ Cat} \\
\cmidrule(lr){2-7} \cmidrule(lr){8-13}
CycleDiff~\cite{cyclediff} & 52.78 & 1.470 & 0.484 & \textbf{0.595} & \textbf{4.13} & -- & 26.46 & 0.362 & \textbf{0.384} & \textbf{0.603} & 4.52 & -- \\
StarGAN v2~\cite{choi2020starganv2} & 55.52 & 1.526 & 3.169 & 0.269 & 4.91 & \textbf{0.480} & \textbf{24.31} & 0.338 & 2.306 & 0.269 & 5.40 & \textbf{0.412} \\
\rowcolor{gray!10}CycleDrift (Ours) & \underline{43.46} & \underline{0.776} & \underline{0.397} & \underline{0.538} & \underline{4.16} & -- & 26.24 & \underline{0.328} & 0.494 & \underline{0.566} & \textbf{3.82} & -- \\
\rowcolor{gray!10}CycleDrift-Z (Ours) & \textbf{39.87} & \textbf{0.462} & \textbf{0.334} & 0.535 & 4.40 & \underline{0.266} & \underline{25.78} & \textbf{0.311} & \underline{0.480} & 0.565 & \underline{3.85} & \underline{0.067} \\
\midrule[\heavyrulewidth]
 & \multicolumn{6}{c}{Wild $\rightarrow$ Dog} & \multicolumn{6}{c}{Dog $\rightarrow$ Wild} \\
\cmidrule(lr){2-7} \cmidrule(lr){8-13}
CycleDiff~\cite{cyclediff} & 51.07 & 1.261 & \underline{0.451} & \textbf{0.564} & \underline{3.60} & -- & 33.29 & 0.997 & \textbf{0.486} & \textbf{0.618} & 3.49 & -- \\
StarGAN v2~\cite{choi2020starganv2} & 54.40 & 1.494 & 2.988 & 0.242 & 4.62 & \textbf{0.472} & \textbf{16.28} & 0.241 & 2.385 & 0.249 & 5.02 & \textbf{0.457} \\
\rowcolor{gray!10}CycleDrift (Ours) & \underline{44.75} & \underline{0.798} & 0.453 & \underline{0.518} & \textbf{3.36} & -- & 18.53 & \underline{0.229} & 0.669 & \underline{0.539} & \textbf{3.34} & -- \\
\rowcolor{gray!10}CycleDrift-Z (Ours) & \textbf{39.01} & \textbf{0.350} & \textbf{0.383} & 0.505 & 3.61 & \underline{0.238} & \underline{17.73} & \textbf{0.228} & \underline{0.667} & 0.532 & \underline{3.48} & \underline{0.241} \\
\midrule[\heavyrulewidth]
 & \multicolumn{6}{c}{Male $\rightarrow$ Female} & \multicolumn{6}{c}{Female $\rightarrow$ Male} \\
\cmidrule(lr){2-7} \cmidrule(lr){8-13}
CycleDiff~\cite{cyclediff} & 34.68 & 1.303 & \underline{1.274} & \textbf{0.742} & \underline{2.64} & -- & 36.47 & 1.157 & 1.686 & \textbf{0.689} & \textbf{3.76} & -- \\
StarGAN v2~\cite{choi2020starganv2} & 38.72 & 1.702 & 2.578 & 0.321 & 6.72 & \textbf{0.445} & 40.42 & 1.334 & 2.855 & 0.318 & 6.79 & \textbf{0.457} \\
UNSB~\cite{kim2024unsb} & 42.47 & 2.550 & 3.220 & 0.636 & \textbf{2.61} & -- & -- & -- & -- & -- & -- & -- \\
\rowcolor{gray!10}CycleDrift (Ours) & \underline{24.90} & \underline{0.256} & \textbf{1.222} & \underline{0.653} & 3.56 & -- & \underline{27.70} & \textbf{0.315} & \textbf{1.558} & 0.635 & 4.05 & -- \\
\rowcolor{gray!10}CycleDrift-Z (Ours) & \textbf{24.62} & \textbf{0.237} & 1.278 & 0.651 & 3.57 & \underline{0.133} & \textbf{27.61} & \underline{0.319} & \underline{1.606} & \underline{0.636} & \underline{4.04} & \underline{0.081} \\
\bottomrule
\end{tabular}
\end{table*}

\noindent \textbf{Quantitative Comparison.}
\cref{tab:supp_baselines} reports the results across tasks. 
Among the baselines, CycleDiff is the strongest competitor. On Male $\to$ Female, \mbox{CycleDrift} surpasses the five-step UNSB in realism with comparable SSIM~\cite{ssim}, though UNSB attains lower DINO-Struct-Dist (DINO-S, $\times100$)~\cite{tumanyan2022splicing}. 
Meanwhile, \mbox{CycleDrift-Z} achieves lower KID ($\times100$)~\cite{kid} and CMMD~\cite{jayasumana2024rethinking} than StarGAN v2 in all six directions, and lower FID~\cite{fid} in four, remaining comparable on Dog $\to$ Cat ($25.78$ vs.\ $24.31$) and Dog $\to$ Wild ($17.73$ vs.\ $16.28$).
Notably, StarGAN v2 sacrifices structural faithfulness for diversity (LPIPS~\cite{lpips} $0.41$--$0.48$ vs.\ $0.07$--$0.27$), exhibiting roughly half the SSIM of \mbox{CycleDrift-Z} ($0.242$--$0.321$ vs.\ $0.505$--$0.651$) and worse DINO-S across all tasks. This suggests StarGAN v2 achieves translation without preserving input characteristics, which we verify in the following qualitative analysis.

\begin{figure*}[t]
    \centering
    \includegraphics[width=\linewidth]{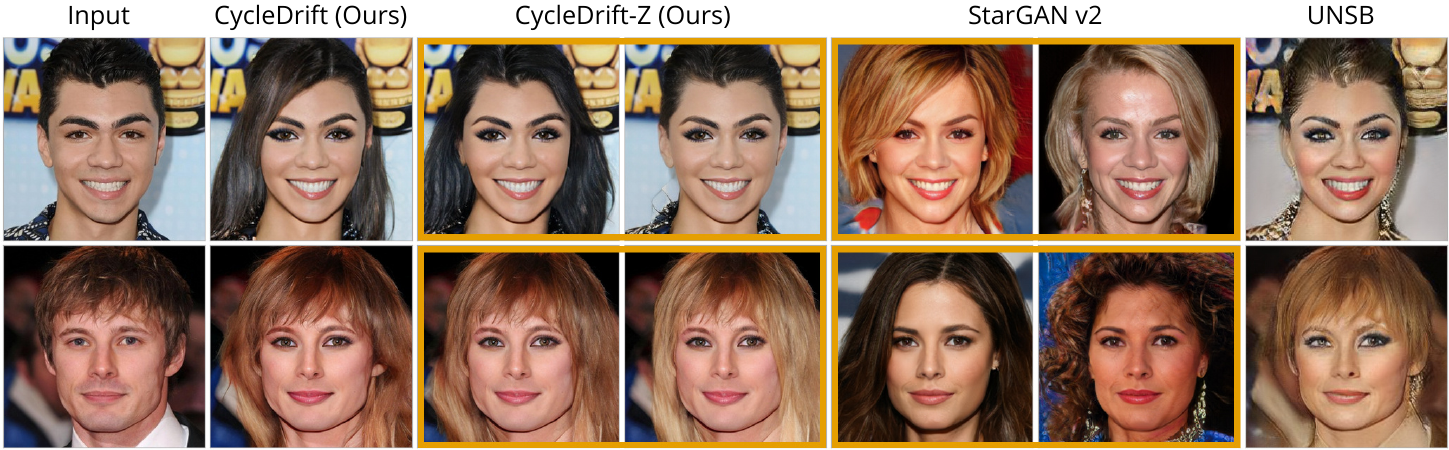}
    \caption{\textbf{Qualitative comparison for Male $\to$ Female.} Multimodal models show two sampled outputs (framed columns).}
    \label{fig:male2female}
\end{figure*}

\begin{figure*}[p]
    \centering
    \includegraphics[width=\linewidth]{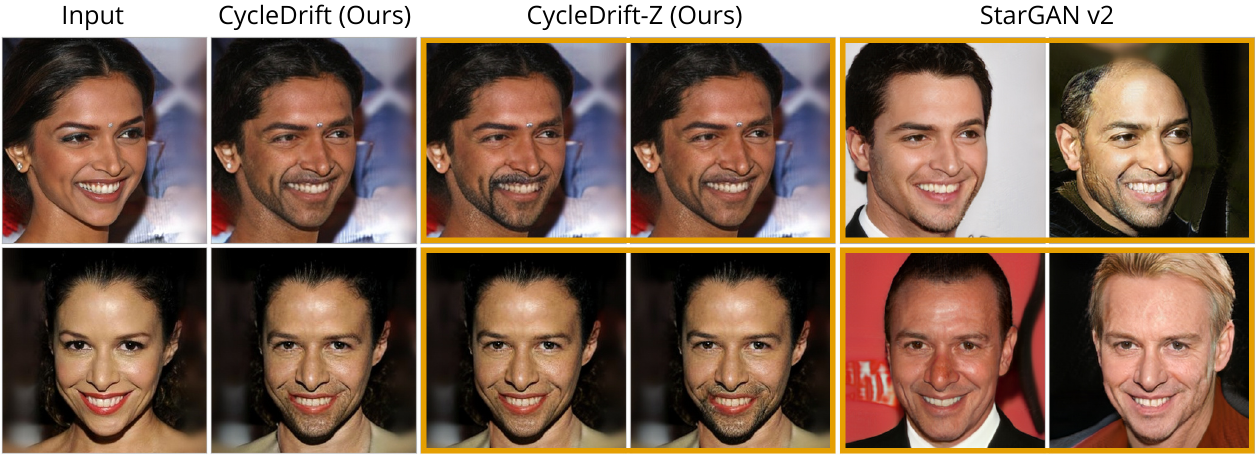}
    \caption{\textbf{Qualitative comparison for Female $\to$ Male.} Multimodal models show two sampled outputs (framed columns).}
    \label{fig:female2male}
\end{figure*}

\begin{figure*}[p]
    \centering
    \includegraphics[width=\linewidth]{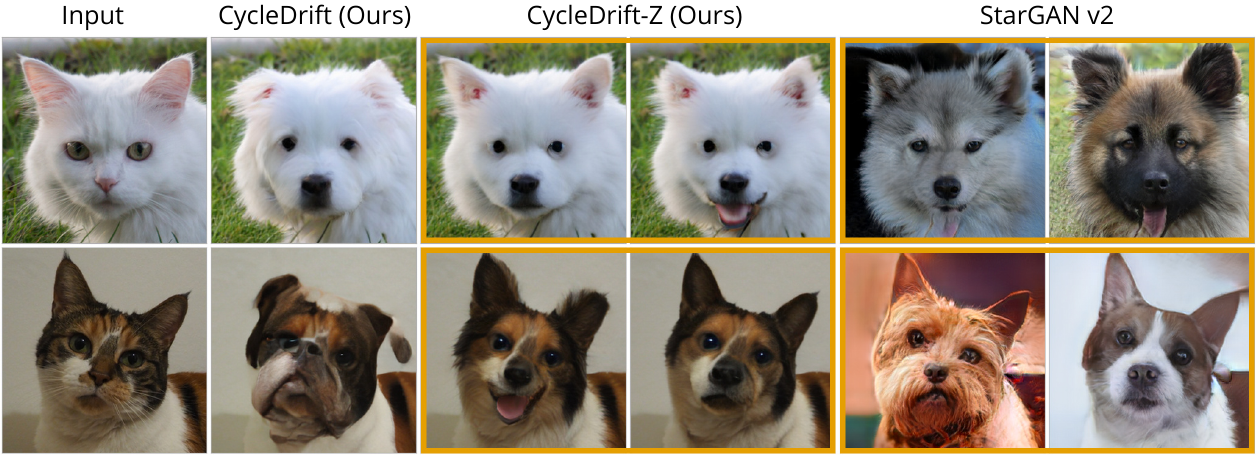}
    \caption{\textbf{Qualitative comparison for Cat $\to$ Dog.} Multimodal models show two sampled outputs (framed columns).}
    \label{fig:cat2dog}
\end{figure*}

\begin{figure*}[p]
    \centering
    \includegraphics[width=\linewidth]{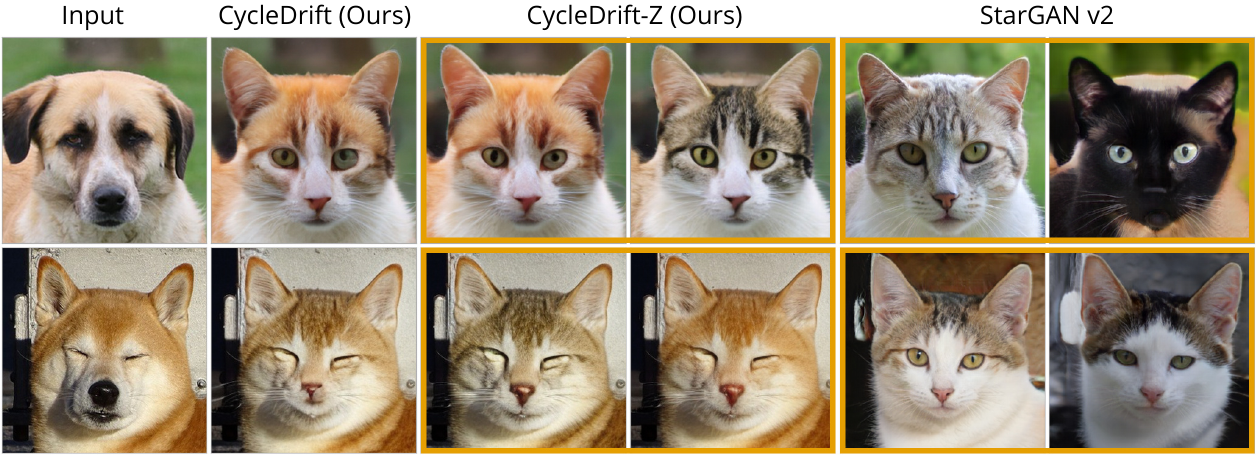}
    \caption{\textbf{Qualitative comparison for Dog $\to$ Cat.} Multimodal models show two sampled outputs (framed columns).}
    \label{fig:dog2cat}
\end{figure*}

\begin{figure*}[p]
    \centering
    \includegraphics[width=\linewidth]{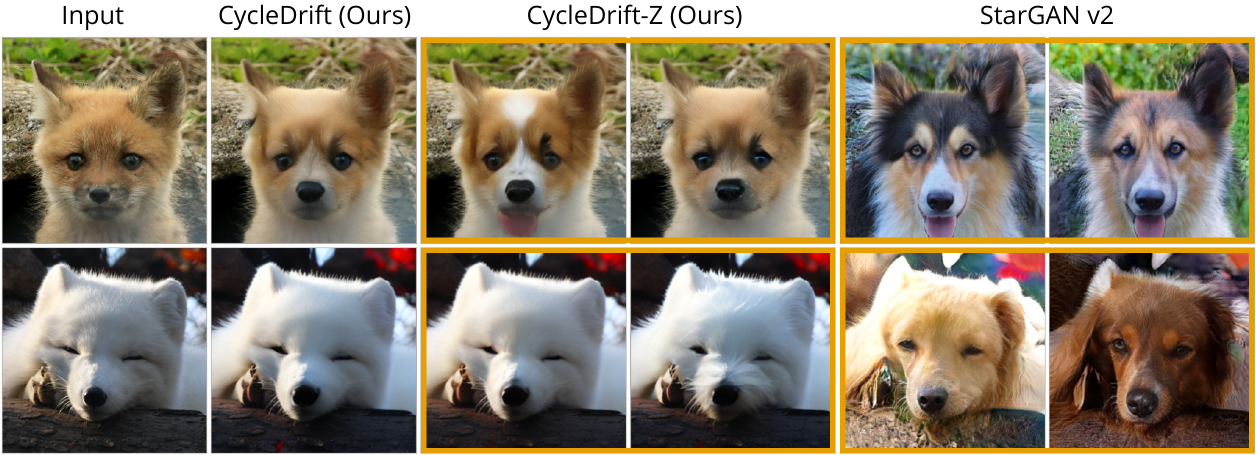}
    \caption{\textbf{Qualitative comparison for Wild $\to$ Dog.} Multimodal models show two sampled outputs (framed columns).}
    \label{fig:wild2dog}
\end{figure*}

\begin{figure*}[p]
    \centering
    \includegraphics[width=\linewidth]{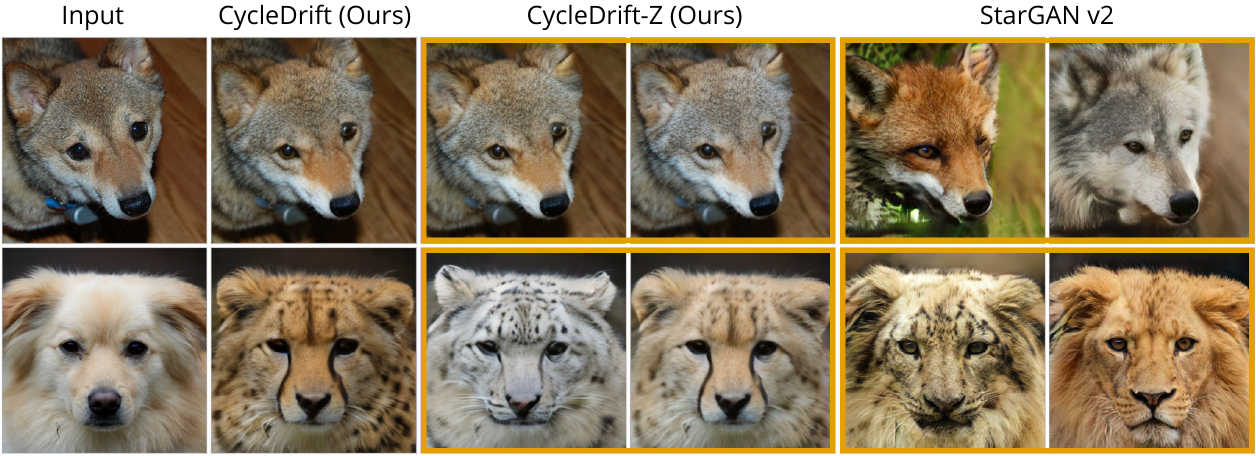}
    \caption{\textbf{Qualitative comparison for Dog $\to$ Wild.} Multimodal models show two sampled outputs (framed columns).}
    \label{fig:dog2wild}
\end{figure*}

\noindent \textbf{Qualitative Comparison.}
\cref{fig:male2female} shows qualitative comparisons on Male $\to$ Female, with additional comparisons against StarGAN v2 in \cref{fig:cat2dog,fig:dog2cat,fig:dog2wild,fig:wild2dog,fig:female2male}. 
UNSB preserves the input layout but introduces color shifts and visual artifacts, yielding less clean generations. 
Consistent with its low SSIM, StarGAN v2 achieves diversity by altering the global image structure, retaining only the coarse source pose but changing identity in face translation (\cref{fig:male2female,fig:female2male}), as well as backgrounds and accessories. 
In contrast, \mbox{CycleDrift} makes minimal modifications to the input, and \mbox{CycleDrift-Z} extends this behavior by varying target attributes while preserving the input's semantics. 
Furthermore, \mbox{CycleDrift-Z} outperforms \mbox{CycleDrift} in challenging cases (e.g., the second example in \cref{fig:cat2dog}), in agreement with our quantitative realism findings in \cref{sec:quantitative}. This gain may stem from relaxing the one-to-one mapping constraint.

\section{Ablations} \label{sec:supp_abl}

We expand upon the ablation studies presented in \cref{sec:ablations}.

\smallskip \noindent \textbf{Discrete vs.\ Continuous Latents.}
Here, we detail the methodology used in the latent ablation. We compare discrete codes against continuous Gaussian latents~\cite{bicyclegan,almahairi2018augmented} by sweeping the latent size $C \in \{1, 2, 4, \dots, 64\}$ for both variants, where $C$ denotes the number of codebook entries in the discrete case and the Gaussian dimension in the continuous case. Within each variant, runs differ only in $C$. Furthermore, to prevent test-set tuning, the final \mbox{CycleDrift-Z} model for Male $\leftrightarrow$ Female translation ($C=64$) was fixed beforehand and trained separately from this ablation.

A latent $z$ is mapped to a single $768$-dimensional vector $c$ that modulates every block via adaLN (\cref{sec:supp_drifting}).
The Gaussian variant samples $z \sim \mathcal{N}(0, I)$, a $C$-dimensional vector projected to $c = Wz$ using a learned matrix $W$. This matrix follows the same parameterization as the codebook, but linearly rather than indexed. Consequently, the continuous and discrete cases differ only in the distribution of $z$.

Likewise, the recovery encoders are identical except for their outputs: $C$ logits for the discrete code versus a mean and log-variance for each of the $C$ dimensions in the Gaussian variant. Both variants use a latent loss weight of $\lambda_{\text{lat}} = 50$.
As described in \cref{sec:cycledrift_z}, the discrete code is recovered via classification and fed into the cyclic reconstruction as a one-hot sample, which always corresponds to a valid codebook index and needs no further regularization.
In the Gaussian variant, the latent loss is the $L_1$ distance between the predicted mean and $z$, while the cyclic reconstruction receives a reparameterized Gaussian sample from the encoder's posterior, regularized by its KL divergence to $\mathcal{N}(0, I)$ with weight $\lambda_{\text{KL}} \ge 0$, as in BicycleGAN~\cite{bicyclegan}.
Specifically, for the $X \to Y$ translation direction in the Gaussian case, we denote the continuous recovery encoder by $\tilde{E}_Y: X \times Y \to \mathbb{R}^C \times \mathbb{R}^C$, which yields $\tilde{E}_Y(x, F_{XY}(x, z)) = (\mu_{x,z}, \log \sigma_{x,z}^2)$. Therefore, the continuous latent loss (which replaces \cref{eq:lat}) is
\begin{equation} \label{eq:lat_continuous}
\tilde{\mathcal{L}}_{\text{lat}}^{X \to Y}
  = \mathbb{E}_{\substack{x \sim p_X \\ z \sim \mathcal{N}(0, I)}}\!\left[\| \mu_{x,z} - z \|_1 \right].
\end{equation}

Combining both directions, the full objective becomes
\begin{equation} \label{eq:cont_cycledrift_z}
\begin{aligned}
\tilde{\mathcal{L}}_{\text{cyc-drift-Z}}
  &= \tilde{\mathcal{L}}_{\text{cyc-drift}} + \lambda_{\text{lat}} \left(\tilde{\mathcal{L}}_{\text{lat}}^{X \to Y} + \tilde{\mathcal{L}}_{\text{lat}}^{Y \to X}\right) \\
  &\quad + \lambda_{\text{KL}} \left(\mathcal{L}_{\text{KL}}(\tilde{E}_Y) + \mathcal{L}_{\text{KL}}(\tilde{E}_X)\right),
\end{aligned}
\end{equation}
which mirrors \cref{eq:cycledrift_z} with the modified latent loss $\tilde{\mathcal{L}}_{\text{lat}}$ and the added KL loss $\mathcal{L}_{\text{KL}}$.
BicycleGAN weights this KL term against the cycle loss using a ratio of $10^{-3}$. With $\lambda_{\text{cyc}} = 100$ (our value), this yields $\lambda_{\text{KL}} = 0.1$, which we use across all latent sizes, including BicycleGAN's own choice of $8$.
Testing other weights at $C = 8$ confirms this choice: smaller values ($\lambda_{\text{KL}} \in \{0, 0.01\}$) yield nearly deterministic posteriors whose samples collapse to the predicted mean without effective regularization toward $\mathcal{N}(0, I)$, whereas $\lambda_{\text{KL}} = 1$ induces posterior collapse due to over-regularization.

\smallskip \noindent \textbf{Feature Extractor.} 
To compute the drifting loss, the frozen latent MAE encoders provided by Deng \etal~\cite{deng2026drifting} extract features at the stem, at the output of each of the four stages, and after every second residual block within each stage, yielding multi-scale representations that supply richer gradient information during training. For DINOv2-B we extract features after every second transformer block (blocks 1, 3, 5, 7, 9, and 11). This keeps the multi-level extraction protocol comparable, although the two feature extractors also differ in architecture, pretraining, and size (\cref{tab:suppl_training_cost}).

\begin{table*}[t]
    \centering
    \small
    \caption{\textbf{Effect of cycle consistency on paired datasets.} CycleDrift and CycleDrift-Z (MAE-640) trained without (\emph{w/o}) and with (\emph{w/}) the cycle-consistency loss (\emph{$\mathcal{L}_{\text{cyc}}$}). We report test-set means over 10 training seeds on WHU-OPT-SAR and Edges2Shoes (best result per model in \textbf{bold}). \emph{src}: measured against the source input; \emph{GT}: against the ground-truth target. \emph{Seeds} and $p$-value: number of seeds in which $\mathcal{L}_{\text{cyc}}$ worsens realism (FID) or improves faithfulness (SSIM, PSNR), and one-sided paired Wilcoxon signed-rank $p$-value for this effect.}
    \label{tab:supp_cycle}
    \setlength{\tabcolsep}{1.8pt}
    \renewcommand{\arraystretch}{1.4}
    \setlength{\aboverulesep}{0pt}\setlength{\belowrulesep}{0pt}
    \setlength{\cmidrulekern}{1.5pt}
    \begin{tabular}{@{}lc *{8}{w{c}{38pt}}@{}}
    \toprule
     & & \multicolumn{4}{c}{SAR $\rightarrow$ RGB} & \multicolumn{4}{c}{Edges $\rightarrow$ Shoes} \\
    \cmidrule(lr){3-6} \cmidrule(lr){7-10}
     & & Realism & \multicolumn{3}{c}{Faithfulness} & Realism & \multicolumn{3}{c}{Faithfulness} \\
    \cmidrule(lr){3-3} \cmidrule(lr){4-6} \cmidrule(lr){7-7} \cmidrule(lr){8-10}
    Model & & FID $\downarrow$ & SSIM$_\text{src}$ $\uparrow$ & SSIM$_\text{GT}$ $\uparrow$ & PSNR$_\text{GT}$ $\uparrow$ & FID $\downarrow$ & SSIM$_\text{src}$ $\uparrow$ & SSIM$_\text{GT}$ $\uparrow$ & PSNR$_\text{GT}$ $\uparrow$ \\
    \midrule
    \multirow{4}{*}{CycleDrift} & w/o $\mathcal{L}_{\text{cyc}}$ & \textbf{56.65} & 0.077 & 0.436 & 17.56 & \textbf{47.64} & 0.605 & 0.685 & 14.45 \\
     & w/ $\mathcal{L}_{\text{cyc}}$ & 60.25 & \textbf{0.128} & \textbf{0.477} & \textbf{19.11} & 47.84 & \textbf{0.625} & \textbf{0.697} & \textbf{14.79} \\
    \cmidrule(lr){2-10}
     & Seeds & 8/10 & 9/10 & 10/10 & 8/10 & 5/10 & 10/10 & 10/10 & 9/10 \\
     & $p$-value & 0.019 & 0.002 & 0.001 & 0.024 & 0.312 & 0.001 & 0.001 & 0.005 \\
    \midrule
    \multirow{4}{*}{CycleDrift-Z} & w/o $\mathcal{L}_{\text{cyc}}$ & \textbf{52.99} & 0.101 & 0.463 & 18.57 & 48.35 & 0.612 & 0.679 & 14.09 \\
     & w/ $\mathcal{L}_{\text{cyc}}$ & 55.91 & \textbf{0.146} & \textbf{0.493} & \textbf{19.88} & \textbf{47.95} & \textbf{0.629} & \textbf{0.688} & \textbf{14.31} \\
    \cmidrule(lr){2-10}
     & Seeds & 10/10 & 10/10 & 10/10 & 10/10 & 3/10 & 10/10 & 10/10 & 7/10 \\
     & $p$-value & 0.001 & 0.001 & 0.001 & 0.001 & 0.812 & 0.001 & 0.001 & 0.042 \\
    \bottomrule
    \end{tabular}
\end{table*}

\smallskip \noindent \textbf{Cycle Consistency.} 
We extend the results from the cycle-consistency ablation in \cref{sec:ablations}, focusing on the paired datasets WHU-OPT-SAR (SAR $\to$ RGB) and Edges2Shoes (Edges $\to$ Shoes), whose ground-truth correspondences are ignored during training. We evaluate faithfulness not only against the source image, as in \cref{sec:quantitative}, but also against the target image using PSNR and SSIM. We omit PSNR with respect to the source, as pixel-wise agreement with an input from a different modality is not meaningful. For each dataset, we train both \mbox{CycleDrift} and \mbox{CycleDrift-Z} with and without the cycle-consistency loss ($\mathcal{L}_{\text{cyc}}$) across 10 random training seeds. \cref{tab:supp_cycle} reports test-set metric mean values, how often $\mathcal{L}_{\text{cyc}}$ worsens realism or improves faithfulness, and one-sided paired Wilcoxon signed-rank $p$-values ($p$).

\begin{figure*}[tb]
    \centering
    \includegraphics[width=\linewidth]{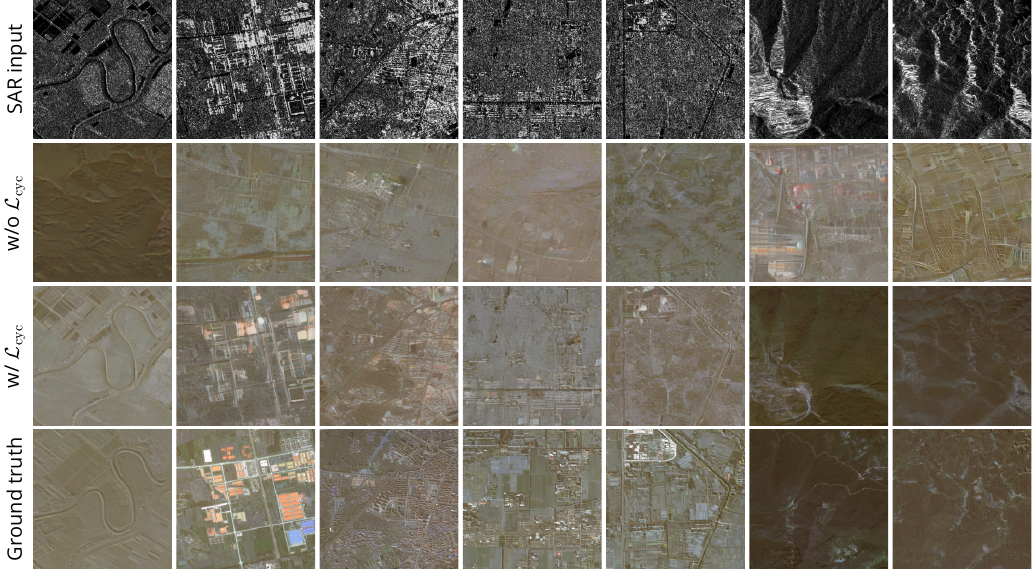}
    \caption{\textbf{Effect of cycle consistency on WHU-OPT-SAR.} Qualitative comparison of \mbox{CycleDrift} translations (SAR $\to$ RGB) trained without (\emph{w/o}) and with (\emph{w/}) the cycle-consistency loss ($\mathcal{L}_{\text{cyc}}$) on representative samples.}
    \label{fig:satellite_cycle_ablation}
\end{figure*}

Adding $\mathcal{L}_{\text{cyc}}$ increases SSIM (to source and target) and PSNR for both model variants and on both datasets. The improvements are significant ($p<0.05$ in every case) and hold in at least 7 of the 10 seeds. On Edges2Shoes, PSNR is lower than on WHU-OPT-SAR (14.09--14.79 vs.\ 17.56--19.88\,dB), likely because the edge map does not determine a shoe's color, which varies widely across the dataset (unlike the narrow palette of satellite images), so even a faithful translation can differ from the ground truth in color.

This faithfulness gain can come at the cost of realism, consistent with the trade-off in \cref{fig:cycle_tradeoff}. On WHU-OPT-SAR, FID worsens with $\mathcal{L}_{\text{cyc}}$: $56.65 \to 60.25$ for \mbox{CycleDrift} and $52.99 \to 55.91$ for \mbox{CycleDrift-Z}, degrading in 8 and 10 seeds, respectively. However, on Edges2Shoes, FID shifts only marginally for both models ($47.64 \to 47.84$ for \mbox{CycleDrift} and $48.35 \to 47.95$ for \mbox{CycleDrift-Z}), with neither difference reaching statistical significance ($p=0.312$ and $p=0.812$, respectively). Thus, on this dataset, $\mathcal{L}_{\text{cyc}}$ improves faithfulness with little sacrifice in realism.

\begin{figure*}[tb]
    \centering
    \includegraphics[width=\linewidth]{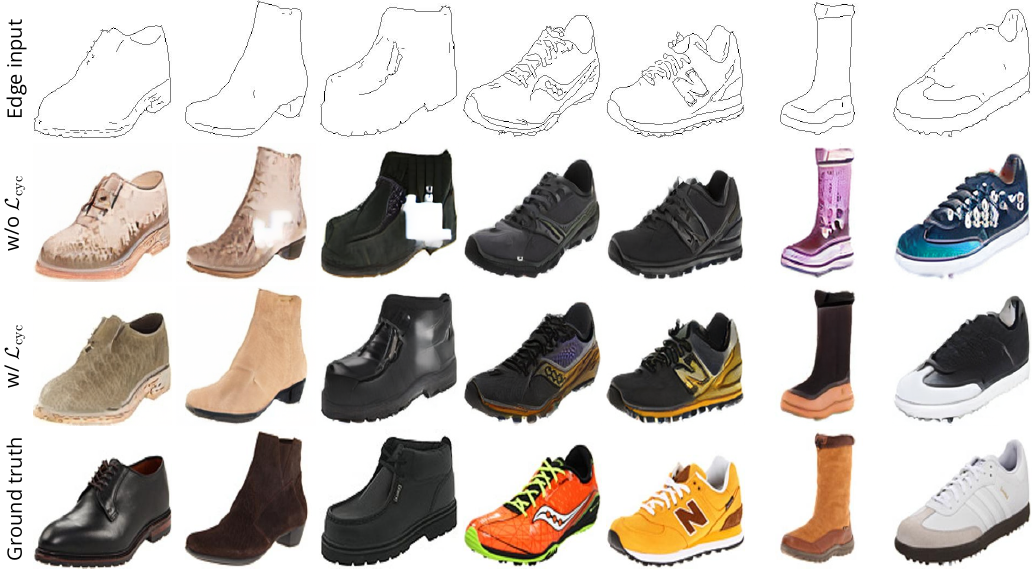}
    \caption{\textbf{Effect of cycle consistency on Edges2Shoes.} Qualitative comparison of \mbox{CycleDrift} translations (Edges $\to$ Shoes) trained without (\emph{w/o}) and with (\emph{w/}) the cycle-consistency loss ($\mathcal{L}_{\text{cyc}}$) on representative samples.}
    \label{fig:e2s_cycle_ablation}
\end{figure*}

\cref{fig:satellite_cycle_ablation,fig:e2s_cycle_ablation} show \mbox{CycleDrift}'s translations on WHU-OPT-SAR and Edges2Shoes, respectively, with and without $\mathcal{L}_{\text{cyc}}$. On WHU-OPT-SAR, the model without $\mathcal{L}_{\text{cyc}}$ frequently drops or invents scene structure. It omits the river and field layout in the first column, replaces built-up areas with featureless fields in columns two through five, and hallucinates an urban area over the gorge and fields across the mountains in the final two columns. With $\mathcal{L}_{\text{cyc}}$, the translations follow the input geometry and recover the river, road grid, building blocks, and dark mountainous terrain of the ground truth. Similarly, on Edges2Shoes, the model without $\mathcal{L}_{\text{cyc}}$ produces broken textures (first three columns), loses encoded logos (columns four and five), and adds unrealistic patterns (last two columns). With $\mathcal{L}_{\text{cyc}}$, the shoes have cleaner, consistent textures and logo shapes are preserved.

\section{Ethical Considerations} \label{sec:supp_ethics}

\noindent \textbf{Potential Misuse.}
Like other image translation and editing methods, CycleDrift could be used to alter a person's apparent attributes or generate misleading visual content, and its low inference cost makes such edits easier. Our Male $\leftrightarrow$ Female experiments follow the binary gender attribute of CelebA-HQ, a standard benchmark; this labeling does not reflect the diversity of gender identity and expression. Although our models are trained on public benchmarks at $256{\times}256$ resolution and still exhibit visible artifacts on video (\cref{sec:supp_qualitative}), synthetic media detection and content provenance remain important complementary safeguards. Current detectors often struggle to generalize to unseen generators~\cite{cao2026detectors}, and recent work embeds watermarks inside the generation process of video diffusion models~\cite{zhu2026sigmark}. For example, since CycleDrift decodes via SD-VAE, fine-tuning its decoder to embed an invisible watermark~\cite{huang2025video} is a plausible extension. However, these watermarks, including decoder-tuned ones, remain vulnerable to diffusion-based removal attacks~\cite{shamshad2026raven} and cannot serve as the only safeguard.

\smallskip \noindent \textbf{User Preference Study.}
Fifteen observers participated in our study (\cref{sec:user_study}). Participation was voluntary and anonymous: participants accepted the study terms on the evaluation interface before starting and could withdraw at any time. Only their responses were recorded, with no personally identifiable information collected or stored. Because the study involved minimal risk and gathered no personal data, formal ethics board review was not required.

\end{document}